%% file: main.tex
\documentclass[letterpaper]{article}
\usepackage[preprint]{aaai2027}

\usepackage[hyphens]{url}
\usepackage{graphicx}
\usepackage{natbib}
\usepackage{caption}
\usepackage{amsmath,amssymb,amsthm,mathtools,bm}
\usepackage{algorithm}
\usepackage{algorithmic}
\usepackage{booktabs}
\usepackage{colortbl}
\usepackage{multirow}

\newtheorem{proposition}{Proposition}[section]
\title{Causally De-duplicated On-Policy Distillation}
\author{
    Meijia Chen\textsuperscript{\rm 1},
    Chen Zhao\textsuperscript{\rm 2},
    Meimei Zhang\textsuperscript{\rm 3},
    Xiaoyu Deng\textsuperscript{\rm 4},
    Haoliang Zhang\textsuperscript{\rm 5},\\
    Yixue Liu\textsuperscript{\rm 6},
    Nyutian Long\textsuperscript{\rm 2},
    Yang Lin\textsuperscript{\rm 4},
    Xander Zhang\textsuperscript{\rm 6,7}\corresponding
}
\affiliations{
    \textsuperscript{\rm 1}\,Rutgers University\quad
    \textsuperscript{\rm 2}\,New York University\quad
    \textsuperscript{\rm 3}\,Amazon\quad
    \textsuperscript{\rm 4}\,University of Pennsylvania\\
    \textsuperscript{\rm 5}\,University of Oklahoma\quad
    \textsuperscript{\rm 6}\,Carnegie Mellon University\quad
    \textsuperscript{\rm 7}\,National University of Singapore
}

\begin{document}

\maketitle
\pagestyle{plain}
\thispagestyle{plain}

\begin{abstract}
Distilling long-form reasoning into smaller language models is essential for
affordable deployment, but standard on-policy distillation supervises every
downstream disagreement, repeatedly charging one upstream error and wasting
teacher computation. We aim to identify the student decision that causally
governs eventual success and focus supervision there while retaining the
student's own training distribution. We introduce Causally De-duplicated
On-Policy Distillation (CD-OPD), which measures how teacher repairs at
individual steps change final verifier success and learns a minimum-norm
linear predictor over student representations to locate the highest-impact
step. During training, CD-OPD applies the standard reverse-KL loss only at the
predicted positive-effect step in the original student trajectory; repaired
branches provide causal credit but never serve as training targets. With a
Qwen3-1.7B student, CD-OPD raises average Avg@16 accuracy from 27.7\% to
34.4\% across eight mathematical reasoning benchmarks and average pass@1 from
52.9\% to 58.2\% across HumanEval+, MBPP+, and LiveCodeBench, while using
0.49 times the teacher-processed tokens and 0.73 times the training FLOPs of
full OPD. These results show that causal de-duplication can improve selective
distillation across mathematics, code, model scales, and model families
without abandoning on-policy training.
\end{abstract}

\section{Introduction}
\label{sec:introduction}

Long-form reasoning has become central to language-model performance in
mathematics, code generation, and multi-step tool use
\citep{shao2024deepseekmath,guha2025openthoughts,chen-etal-2026-toolforge,
guo2026stateactionoodatoolreliable,wu2026promsa}. Distilling these capabilities
into smaller models is important for making strong reasoning systems more
affordable and deployable, yet long autoregressive trajectories make it
difficult to determine where teacher supervision is genuinely useful.
The central challenge is to obtain high-quality teacher feedback and allocate
it to the decisions that govern eventual reasoning success.

\begin{figure}[t]
    \centering
    \includegraphics[width=\columnwidth]{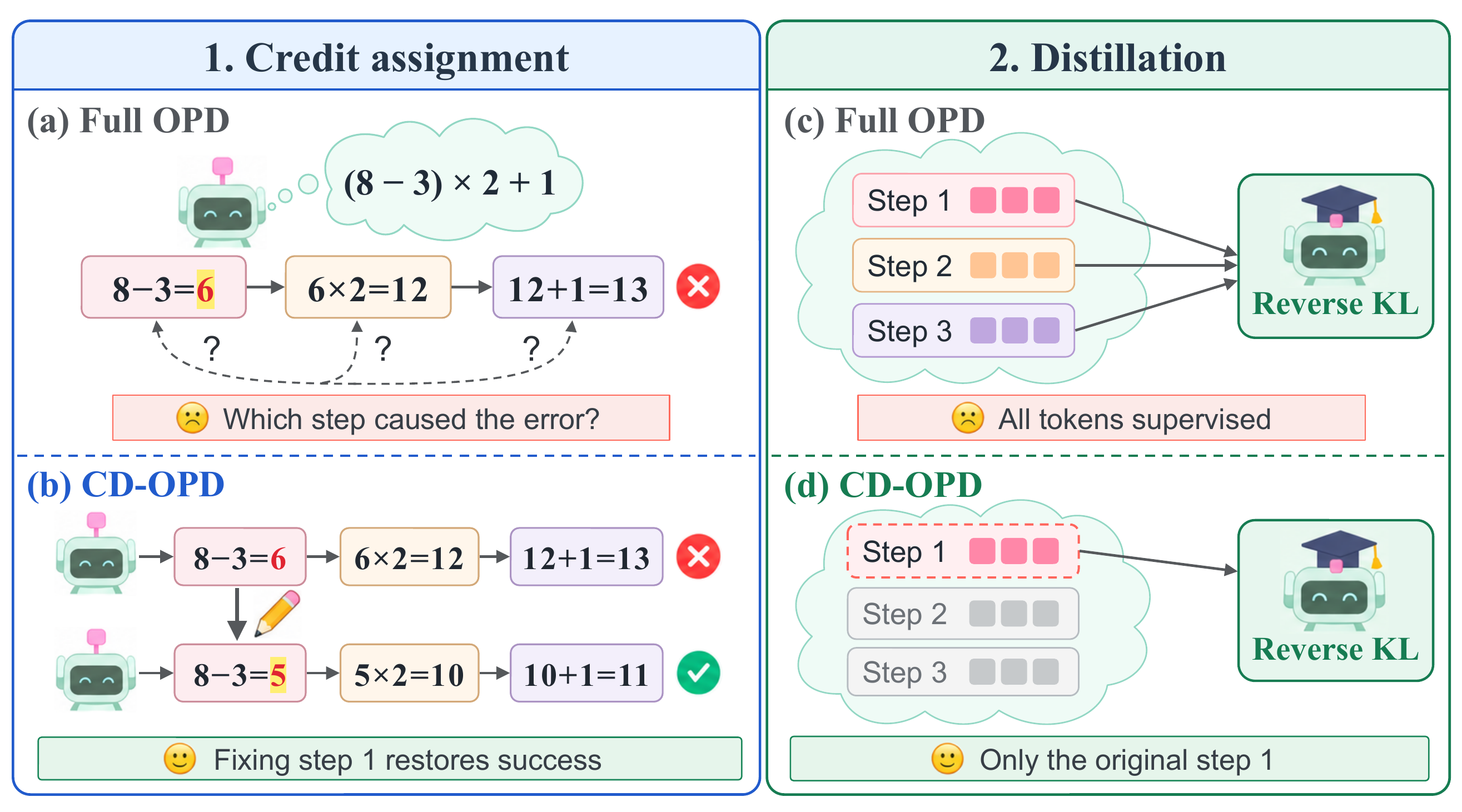}
    \caption{\textbf{One error, three supervised steps under full OPD.}
        In this example, repairing step~1 changes the answer from 13 to 11.
        The repair informs credit assignment. CD-OPD applies reverse KL
        only to the original step with the largest positive predicted
        gain in success probability.}
    \label{fig:teaser_redundant_supervision}
\end{figure}

Conventional sequence distillation learns primarily from teacher-generated
trajectories \citep{kim2016sequence}, which can expose the student to a state
distribution different from the one it encounters at inference time.
On-policy distillation (OPD) addresses this mismatch by querying the teacher on
student-generated states \citep{arora2020imitkd,agarwal2024gkd,jiang2026trace}. However,
standard OPD applies a separate loss at every visited token. In a long
autoregressive derivation, one upstream error can alter the entire subsequent
state sequence, causing many downstream teacher--student disagreements.
Treating these disagreements as independent supervision can therefore
overcount the consequences of a single mistake and spend most of the
distillation budget on its propagated shadow.
Figure~\ref{fig:teaser_redundant_supervision} illustrates how one
arithmetic error affects several steps in a student trajectory.

Recent work cuts training or inference costs through prefix truncation,
stepwise routing, or early stopping
\citep{zhang2026prefix,ye2026rubric,ye2026rethinking,huang2026does}.
Selective supervision uses teacher uncertainty or teacher--student compatibility
\citep{jin2026entropy,xing2026trust}, token importance or filtering
\citep{xu2026tip,li2026fireopd}, and trajectory cues such as divergence,
reflection, refinement, or retracing
\citep{jiang2026topd,zhao2026rosd,jiang2026trd,yu2026stabilizing}.
Yet local disagreement only weakly predicts reward-aligned updates
\citep{armandpour2026unmasking}, and reasoning can recover after an early error
\citep{yang2025beyondfirst}. Disagreement magnitude and error position alone
leave open which downstream losses share a cause.

This paper asks whether OPD can allocate supervision according to a reasoning
step's contribution to eventual success while preserving the student-induced
training distribution. We introduce \emph{Causally De-duplicated On-Policy
Distillation} (CD-OPD), an outcome-grounded framework that identifies the
student decision whose correction would most improve downstream success and
concentrates standard OPD supervision at that original student state.
Corrected branches establish causal credit but never become replacement
training trajectories. CD-OPD can therefore remove redundant supervision
while preserving the defining on-policy advantage.

Our contributions are threefold:
\begin{itemize}
    \item We identify \emph{causal duplication} as a previously overlooked
    source of inefficiency in long-form OPD: one consequential error can cast a
    broad \emph{distillation shadow} containing many correlated losses. Across
    1,620 empirical probes, elevated suffix losses have substantially lower
    effective rank than matched controls; complementary intervention studies
    show that a single consequential step explains 41.6\% of subsequent
    teacher--student divergence.

    \item We develop an outcome-grounded form of selective distillation that
    separates causal sources from their downstream symptoms. CD-OPD preserves
    student-generated states and the standard OPD objective, avoids training on
    teacher-rewritten trajectories, and remains applicable across mathematical
    reasoning, code generation, model scales, and model families.

    \item On the primary backbone, CD-OPD improves the eight-benchmark
    mathematical average from 27.7 to 34.4 over full OPD and exceeds the
    strongest trajectory-changing baseline by 1.8 points. It raises average
    code pass@1 from 52.9 to 58.2 over full OPD while using only
    $0.49\times$ its teacher-processed tokens and $0.73\times$ its total
    training FLOPs. The gains remain significant across three training seeds,
    persist under matched-budget comparisons, and transfer to two additional
    student backbones.
\end{itemize}
\section{Related Work}
\label{sec:related_work}

\paragraph{Student-state on-policy distillation.}
ImitKD mixes fixed and student-generated sequences
\citep{arora2020imitkd}. MiniLLM and GKD use student rollouts for sequence-level reverse KL or token-level teacher feedback
\citep{gu2024minillm,agarwal2024gkd}.
MCD distills responses to multimodal evidence removal~\citep{li2026mcd}.
A variational Bayesian teacher supplies both queries and posterior beliefs~\citep{li2026learning}.
CD-OPD uses the effect of a step repair to select reverse-KL losses
on the original rollout.

\paragraph{Selective supervision for long reasoning.}
Selection can target hard examples \citep{lin2023cs}, preference pairs
\citep{huang2025adaptive,yang2026privacyutility}, update directions \citep{xiao2026not}, or feature
channels \citep{qiao2026zero}. Studies of noisy labels examine causal structure
\citep{lin2024learning} and loss variance \citep{lin2026we}.
Swift Sampler learns sampling rates~\citep{yao2024swiftsampler}, HCDV
values groups~\citep{xiao2026hcdv}, and RDCO discounts redundant demonstrations~\citep{zhang2026rdco}.
ARSM-Agent ranks clinical evidence~\citep{hu2026research}.
Trident weights threat predictions by confidence~\citep{wang2026trident}.
Tutor evaluations distinguish correctness from useful guidance~\citep{yao2026beyond}.
Prefix OPD truncates rollouts \citep{zhang2026prefix}.
EOPD, Veto, and TrOPD adapt targets or masks \citep{jin2026entropy,jang2026veto,xing2026trust}.
TIP, FiRe-OPD, and ReNIO prioritize tokens or trajectories \citep{xu2026tip,li2026fireopd,lin2026renio}.
Disagreement weakly predicts reward-aligned updates \citep{armandpour2026unmasking}.
Step rewards discourage ineffective reasoning \citep{yue2026promotingefficientreasoning}.
One error can trigger many such signals.

\paragraph{Outcome-grounded error localization.}
TOPD probes near-future divergence \citep{jiang2026topd}, ROSD revisits the first error
\citep{zhao2026rosd}, and TRD uses teacher-refined paths \citep{jiang2026trd}.
Hindsight Self-Distillation targets the first divergence from a successful peer \citep{li2026hsd}.
DART-SD locates recovery steps in tool-use graphs \citep{xu2026dart}.
Memory tests compare stated and actual tool choices~\citep{liremember}.
Graphs help trace faults~\citep{ma2026musk,xiao2025joint}.
Self-correction can limit error propagation \citep{yang2025beyondfirst}.
Counterfactual RL isolates actions from later randomness \citep{mesnard2021counterfactual}.
Forked futures probe states via later operations~\citep{ma2026forkedfutures}.
WorkRover uses verifier feedback and turn dependencies \citep{he2026workrover}.
Synthetic web tasks reward verified progress~\citep{zhang2026trustworthyworlds}.
Execution scores~\citep{nair2026rewardblindness} can guide trajectory ranking~\citep{zhang2026solverprogressoutrunsselection}.
Cross-format distillation addresses knowledge conflicts \citep{yu2026format}.
Likelihood-free inference uses simulations to estimate parameters or posteriors
\citep{zhang2025dimensionreduced,zhang2025likelihoodfree}.
CD-OPD estimates repair effects from paired student rollouts and supervises only original steps.

\section{Preliminary Study}
\label{sec:preliminary}

Prior studies vary visual evidence \citep{xiao2026staying,xiao2026rethinking,qiao2026multiple}
or survey responses \citep{qiao2025longitudinal} to probe model decisions.
We perturb one reasoning step and ask whether subsequent losses provide
independent update directions.

\paragraph{Probe.}
In verified-correct, step-delimited rollouts from \textsc{BranchChain}, GSM8K,
and MATH-Algebra, we replace one intermediate step with a syntactically valid
but incorrect edit. A frozen student completes clean and corrupted branches
from their shared prefix; a frozen teacher measures step-mean reverse KL, and
no model is updated. At suffix offset $h$, let
$\Delta\ell_h=[\ell_h^{\mathrm{err}}-\ell_h^{\mathrm{clean}}]_+$.
We measure propagation and gradient diversity by
\[
    A_{\mathrm{loss}}
    =
    \frac{\sum_{h=0}^{H-1}\Delta\ell_h}{\Delta\ell_0+\epsilon},
    \qquad
    r_{\mathrm{eff}}(G)
    =
    \frac{\operatorname{tr}(G)^2}{\operatorname{tr}(G^2)} .
\]
Here $G$ is the Gram matrix of normalized gradients for the
$S_\tau=\sum_h\mathbb I[\Delta\ell_h>0.16]$ elevated suffix steps. Controls
match loss and position using steps from different trajectories. The complete
protocol and additional statistics appear in
Appendices~\ref{app:preliminary} and~\ref{app:preliminary_results}.

\begin{figure}[t]
    \centering
    \includegraphics[width=\columnwidth]{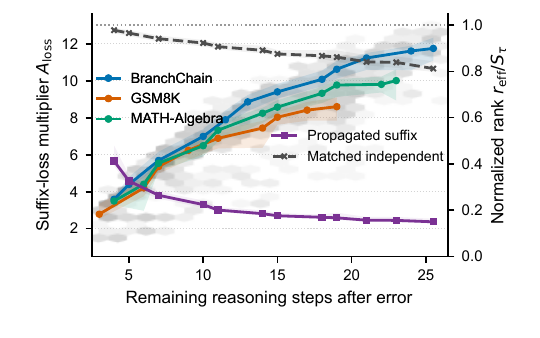}
    \caption{
        \textbf{Single-error propagation and gradient redundancy.}
        Task-wise medians and interquartile ranges of $A_{\mathrm{loss}}$
        (colored), probe density (gray), and pooled median
        $r_{\mathrm{eff}}/S_\tau$ for suffixes and matched controls (right axis).
    }
    \label{fig:preliminary_shadow}
\end{figure}

\paragraph{Results.}
Across 1,620 probes, $A_{\mathrm{loss}}$ increases strongly with the number of
remaining steps (Spearman $\rho_{\mathrm S}=0.851$; median $7.45$, IQR
$5.20$--$9.24$); $88.3\%$ of probes contain at least five elevated steps.
A median shadow nevertheless has $11$ losses but effective rank $2.22$ and
normalized rank $0.20$, versus $0.90$ for matched controls. Moreover, $17.7\%$
of corrupted branches self-recover, with shorter shadows (median $6$ versus
$12$ for persistent failures).

\paragraph{Implication for method design.}
Loss multiplicity overstates error multiplicity, yet local KL and position do
not identify persistent shadows (Appendix~\ref{app:preliminary_results}). We therefore
estimate which repaired step improves eventual success, apply OPD at that
predicted causal root, and avoid repeated supervision of its consequences.

\FloatBarrier
\section{Method}
\label{sec:method}

\begin{figure*}[t]
    \centering
    \includegraphics[width=\textwidth]{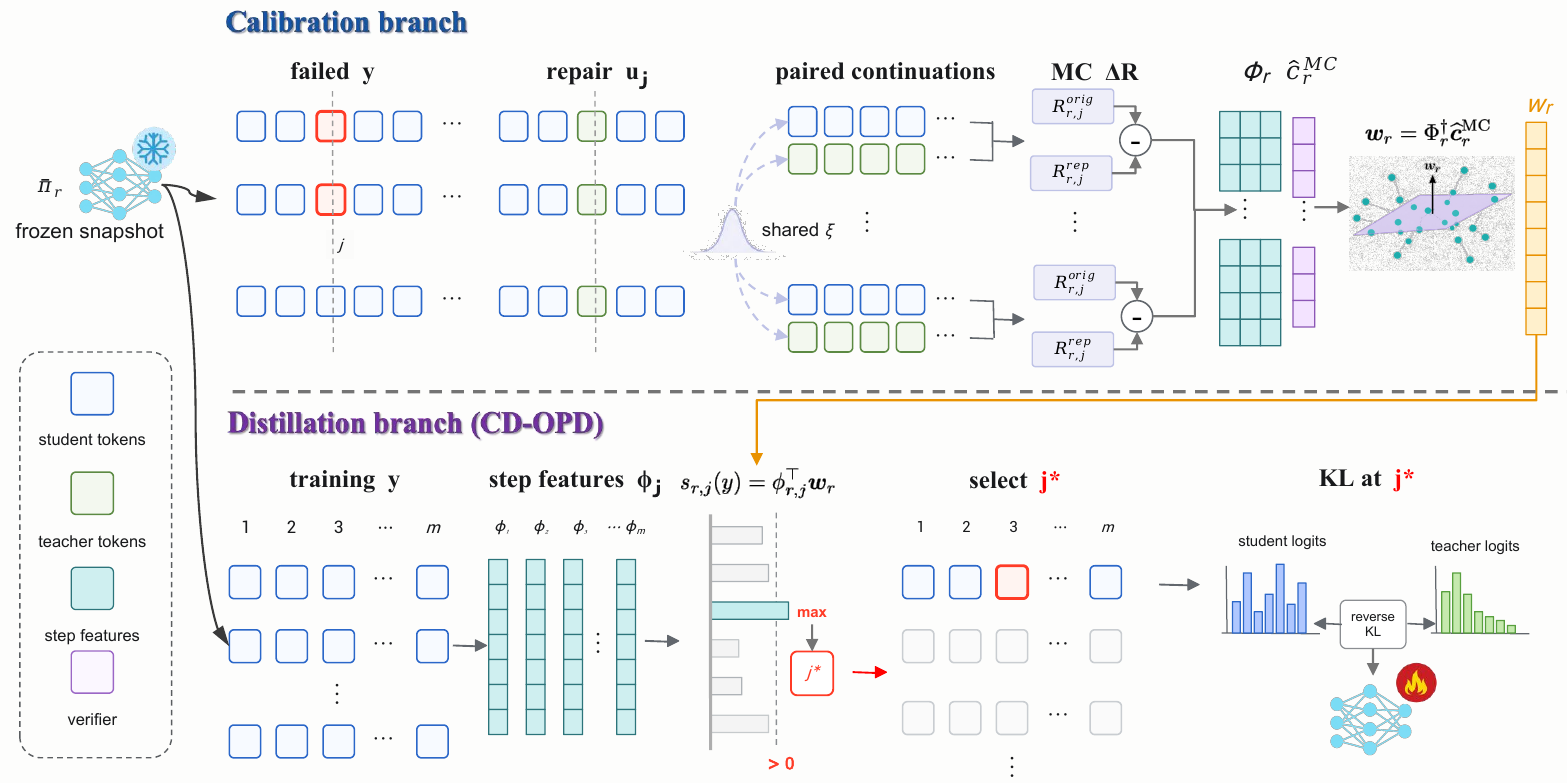}
    \caption{\textbf{Overview of CD-OPD.}
    At each round, a frozen student snapshot produces separate calibration and
    training trajectories. \emph{Top:} For each candidate step $j$ in a failed
    calibration trajectory, the teacher replaces $u_j$, and the snapshot student
    generates paired continuations with shared randomness $\xi$. Differences in
    verifier outcomes provide Monte Carlo repair-effect labels
    $\widehat{\bm c}^{\mathrm{MC}}_r$, which are regressed on step features
    $\Phi_r$ to fit $\bm w_r$. \emph{Bottom:} On an original training trajectory,
    $\bm w_r$ scores all step features. If the maximum score is positive, CD-OPD
    selects $j^\ast$ and applies reverse KL between student and teacher logits
    only to the original tokens of that step. Repaired trajectories are used
    solely for calibration and never serve as training targets.}
    \label{fig:cd_opd_pipeline}
\end{figure*}

Causally De-duplicated On-Policy Distillation (CD-OPD) changes where on-policy distillation is applied, without changing its divergence or replacing student-generated training states. At the start of each training round, we freeze a snapshot of the student and use a calibration buffer of failed trajectories to measure how much a deterministic teacher repair at each reasoning step changes the snapshot student's probability of eventual success. A minimum-norm linear regressor predicts these repair effects from student step representations. On the training buffer from the same snapshot, CD-OPD supervises only the original student step with the largest positive predicted effect. Figure~\ref{fig:cd_opd_pipeline} separates the counterfactual calibration branch from the distillation branch.

\subsection{Problem Setup and Full On-Policy Distillation}
\label{sec:full_opd}

Let $x\sim\mathcal D$ be a verifiable reasoning problem, $\pi_\theta$ the student, and $\pi_{\mathrm{tea}}$ a fixed teacher. At round $r$, the frozen rollout policy $\pi_{\theta_r}$ generates
$y=(y_1,\ldots,y_L)\sim\pi_{\theta_r}(\cdot\mid x)$, and a terminal verifier returns $R(x,y)\in\{0,1\}$. We deterministically split $y$ into $m$ nonempty newline-delimited steps $u_1,\ldots,u_m$. Let $I_j$ be the token indices in $u_j$, $p_j=u_{<j}$ the prefix before that step, and $s_t=(x,y_{<t})$ the original student state at token $t$.

On-policy distillation queries the teacher on these student-induced states,
correcting the occupancy bias of a fixed teacher trajectory
\citep{arora2020imitkd,agarwal2024gkd}. Write
$d_t(\theta)=D_{\mathrm{KL}}(\pi_\theta(\cdot\mid s_t)\|
\pi_{\mathrm{tea}}(\cdot\mid s_t))$ for the token-level reverse KL. The step-local loss and standard full-token OPD objective are
\begin{equation}
\begin{aligned}
    \ell_j(\theta;y)
    &=
    \frac{1}{|I_j|}
    \sum_{t\in I_j}
    d_t(\theta),\\
    \mathcal L_{\mathrm{full}}(\theta;x,y)
    &=
    \sum_{j=1}^{m}\frac{|I_j|}{L}\,\ell_j(\theta;y)
    =
    \frac{1}{L}\sum_{t=1}^{L}d_t(\theta).
\end{aligned}
\label{eq:full_opd}
\end{equation}
The factor $|I_j|/L$ makes Equation~\eqref{eq:full_opd} exactly token-uniform: changing the step parser does not change the full-OPD baseline. CD-OPD retains the same reverse KL but changes the allocation from all $L$ tokens to one selected step.

\subsection{Counterfactual Repair Effect}
\label{sec:counterfactual_effect}

For every step of a failed calibration trajectory, the teacher generates the deterministic replacement
\[
    \widetilde u_j
    =
    \operatorname{GreedyStep}_{\pi_{\mathrm{tea}}}(x,p_j)
\]
from the unchanged student prefix. Generation ends at the first newline or end-of-sequence token and is capped at 128 new tokens. The snapshot student then completes both $p_j\oplus u_j$ and $p_j\oplus\widetilde u_j$. If $Z_{\theta_r}(x,v;\omega)$ denotes a continuation from prefix $v$ under sampling noise $\omega$, the repair effect is
\begin{equation}
\begin{aligned}
    c_{r,j}(x,y)
    =
    \mathbb E_{\omega}\Big[
        &R\!\left(
            x,\,
            p_j\oplus\widetilde u_j
            \oplus Z_{\theta_r}(x,p_j\oplus\widetilde u_j;\omega)
        \right)\\
        -\;&R\!\left(
            x,\,
            p_j\oplus u_j
            \oplus Z_{\theta_r}(x,p_j\oplus u_j;\omega)
        \right)
    \Big].
\end{aligned}
\label{eq:repair_effect}
\end{equation}
The teacher step is deterministic, so $c_{r,j}$ averages only over student continuations. Within each pair, both continuations use the same position-wise Gumbel noise; different pairs use independent noise. Each branch stops at end-of-sequence or after 256 continuation tokens. The exact coupling and termination rules are given in Appendix~\ref{app:coupling}.

We use $M=2$ paired continuations per calibrated step and form
\begin{equation}
    \widehat c^{\mathrm{MC}}_{r,j}
    =
    \frac{1}{M}
    \sum_{k=1}^{M}
    \left[
        R(x,\tau^{\mathrm{rep}}_{r,j,k})
        -
        R(x,\tau^{\mathrm{orig}}_{r,j,k})
    \right],
\label{eq:mc_effect}
\end{equation}
where the two complete trajectories in pair $k$ differ at step $j$ and are otherwise generated by the same snapshot policy. A positive effect means that the teacher replacement increases the snapshot student's expected verifier success; a nonpositive effect provides no basis for supervising that step.

The repair effect is used only to choose where standard OPD is applied. It is not a gradient estimator for the verifier, and the method does not assume that the local reverse-KL update exactly realizes the teacher replacement. This separation permits direct comparison against training on the repaired step while keeping CD-OPD itself on the original student trajectory.

\subsection{Minimum-Norm Effect Prediction}
\label{sec:effect_prediction}

Explicit counterfactual continuations for every training trajectory are prohibitively expensive. For each calibrated step, let $h_{r,j}\in\mathbb R^d$ be the final-transformer-block hidden state at the last token of $u_j$. We cache the normalized feature
$\phi_{r,j}=[h_{r,j}/(\|h_{r,j}\|_2+\epsilon_{\mathrm{num}});1]\in\mathbb R^{d+1}$, with $\epsilon_{\mathrm{num}}=10^{-12}$. Stacking all calibration features and Monte Carlo labels gives $\Phi_r$ and $\widehat{\bm c}^{\mathrm{MC}}_r$. The round-specific predictor is
\begin{equation}
\begin{aligned}
    \bm w_r
    &\in
    \arg\min_{\bm w}
    \left\|
        \Phi_r\bm w-\widehat{\bm c}^{\mathrm{MC}}_r
    \right\|_2^2,\\
    \bm w_r
    &=
    \Phi_r^\dagger\widehat{\bm c}^{\mathrm{MC}}_r
    \quad\text{(minimum-norm solution).}
\end{aligned}
\label{eq:min_norm_fit}
\end{equation}
We fit Equation~\eqref{eq:min_norm_fit} once per round by a float64 SVD and do not train a nonlinear scorer. Appendix~\ref{app:finite_sample} relates Monte Carlo error, predictor error, and conditional root recovery.

\subsection{Root-Selective Distillation}
\label{sec:root_selective_opd}

For a failed training trajectory generated by the same snapshot, we score every step and select the largest score:
\begin{equation}
\begin{aligned}
    s_{r,j}(y)
    &=\phi_{r,j}^{\top}\bm w_r,\\
    \widehat j(y)
    &=\arg\max_{1\leq j\leq m}s_{r,j}(y),\\
    g_r(y)
    &=
    \mathbb I[R(x,y)=0]\,
    \mathbb I[s_{r,\widehat j(y)}(y)>0].
\end{aligned}
\label{eq:root_selection}
\end{equation}
Ties are resolved in favor of the earliest step. The CD-OPD loss is
\begin{equation}
    \mathcal L_{\mathrm{CD}}(\theta;x,y)
    =
    g_r(y)\,\ell_{\widehat j(y)}(\theta;y).
\label{eq:cd_opd_objective}
\end{equation}
Teacher logits are queried only for the selected step and always under the
original student prefixes $s_t$; the repaired trajectory is never an
optimization target. Successful trajectories and failed trajectories without a
positive predicted effect produce no CD-OPD update. The rollout, cached
features, fitted predictor, and selected root are held fixed during each
student update.

CD-OPD assigns one supervised root to each eligible trajectory. Its intended regime is one in which positive repair effects are concentrated on a single step; it does not assert that subsequent rounds must expose or correct additional errors. We report positive-effect concentration and the fraction of gated trajectories as applicability diagnostics.

\subsection{Round-Wise Training Protocol}
\label{sec:training_protocol}

Algorithm~\ref{alg:cd_opd} closes the policy timing within each round. Both calibration and training trajectories are sampled from $\pi_{\theta_r}$ before any parameter update. The fitted predictor therefore scores the same snapshot occupancy distribution on which it was calibrated. The fixed buffer is consumed once to obtain $\theta_{r+1}$, and neither trajectories nor predictors are replayed across rounds.

\begin{algorithm}[t]
\caption{Round-wise CD-OPD}
\label{alg:cd_opd}
\begin{algorithmic}[1]
\REQUIRE Student $\pi_{\theta_1}$, fixed teacher $\pi_{\mathrm{tea}}$, verifier $R$, round prompt sets $\{\mathcal B_r\}_{r=1}^{K}$, $N_{\mathrm{cal}}=256$, $M=2$
\FOR{$r=1,\ldots,K$}
    \STATE Freeze the rollout snapshot $\bar\pi_r\leftarrow\pi_{\theta_r}$.
    \STATE Sample without replacement until collecting $N_{\mathrm{cal}}$ failed calibration trajectories from $\bar\pi_r$.
    \FOR{each calibration step $u_j$}
        \STATE Generate $\widetilde u_j$ greedily with $\pi_{\mathrm{tea}}$.
        \STATE Generate $M$ shared-Gumbel continuation pairs with $\bar\pi_r$ and compute $\widehat c^{\mathrm{MC}}_{r,j}$.
        \STATE Cache $(\phi_{r,j},\widehat c^{\mathrm{MC}}_{r,j})$.
    \ENDFOR
    \STATE Fit $\bm w_r=\Phi_r^\dagger\widehat{\bm c}^{\mathrm{MC}}_r$.
    \STATE Generate and cache all remaining round-$r$ training trajectories and step features with $\bar\pi_r$.
    \STATE Initialize the trainable student at $\theta\leftarrow\theta_r$.
    \FOR{each cached training trajectory $y$}
        \STATE Compute $\widehat j(y)$ and $g_r(y)$ using Equation~\eqref{eq:root_selection}.
        \IF{$g_r(y)=1$}
            \STATE Query teacher logits on original step $u_{\widehat j(y)}$ and update $\theta$ with Equation~\eqref{eq:cd_opd_objective}.
        \ENDIF
    \ENDFOR
    \STATE Set $\theta_{r+1}\leftarrow\theta$ and discard all round-$r$ buffers and $\bm w_r$.
\ENDFOR
\RETURN $\pi_{\theta_{K+1}}$
\end{algorithmic}
\end{algorithm}

Appendix~\ref{app:exact_protocol} specifies segmentation, decoding, and numerical fitting; Appendix~\ref{app:complexity} accounts for calibration and training costs separately.
\section{Experiments}
\label{sec:experiments}

\paragraph{Evaluation questions.}
We organize the experiments around four questions:
\textbf{Q1} Does CD-OPD improve end-task reasoning over full and selective OPD?
\textbf{Q2} Are the gains efficient and consistent across domains, model
scales, and model families?
\textbf{Q3} Does the selected root account for a substantial share of the
downstream distillation loss?
\textbf{Q4} Are the improvements statistically reliable, budget-robust, and
concentrated in the task regimes predicted by causal duplication?

\subsection{Experimental Setup}
\label{sec:experimental_setup}

\paragraph{Benchmarks and metrics.}
The causal-shadow probe uses \textsc{BranchChain}, GSM8K
\cite{cobbe2021gsm8k}, and MATH-Algebra \cite{hendrycks2021math}; it is
excluded from primary averages. For mathematics, we train on 30,720
deduplicated OpenThoughts3-Math prompts \cite{guha2025openthoughts} and
evaluate on MATH-500, AMC 2023, AIME 2024/2025, HMMT
2025--February, OlympiadBench, Minerva Math, and GPQA-Diamond. For code,
we train on TACO \cite{li2023taco} and evaluate on HumanEval+, MBPP+
\cite{liu2023evalplus}, and LiveCodeBench v6 \cite{jain2024livecodebench}.
We report greedy accuracy, Avg@16, and Pass@16 for mathematics and pass@1
and pass@16 for code, together with causal-selection diagnostics and
end-to-end resource use. Appendix~\ref{app:benchmarks_metrics} specifies
data construction, contamination filtering, verifiers, decoding, and all
secondary metrics.

\paragraph{Comparisons and implementation.}
We compare against the base student, teacher, SeqKD
\cite{kim2016sequence}, DistiLLM-2 \cite{ko2025distillm2}, GRPO
\cite{shao2024deepseekmath}, full-trajectory OPD/GKD
\cite{agarwal2024gkd}, diagnostic step-selection controls, and recent OPD
methods under a matched equal-rollout protocol. For the primary
full-OPD, TRD, and CD-OPD comparison, we additionally match
teacher-token and total-FLOP budgets; all calibration is charged.
These three core methods use three training seeds and paired bootstrap
tests, while the broader baseline matrix uses matched single-seed
reproductions. Experiments use Qwen3-1.7B-Base/Qwen3-8B, with Qwen3-4B and DeepSeek-R1-Distill-Qwen transfer settings. Training uses four frozen-snapshot
rounds with $N_{\mathrm{cal}}=256$ and $M=2$. Complete protocols appear in
Appendices~\ref{app:comparison_protocol}--\ref{app:backbones_implementation}.
\definecolor{ResultGroupGray}{gray}{0.965}
\definecolor{ResultOursGray}{gray}{0.90}
\definecolor{ResultGainGray}{gray}{0.46}
\definecolor{ResultBlue}{HTML}{4E79A7}
\definecolor{ResultOrange}{HTML}{E58B3A}
\definecolor{ResultGreen}{HTML}{59A14F}
\definecolor{ResultPurple}{HTML}{9C6BB0}
\definecolor{TakeawayGray}{gray}{0.94}
\newcommand{\resultgroupsquare}[1]{%
    \textcolor{#1}{\rule[-0.05ex]{1.0ex}{1.0ex}}\hspace{0.45em}%
}
\newcommand{\resultgain}[2]{%
    \textbf{#1}\hspace{0.12em}%
    \raisebox{-0.55ex}{\textcolor{ResultGainGray}{\tiny #2}}%
}
\newcommand{\resulttakeaway}[1]{%
    \par\smallskip
    \noindent\begingroup
    \setlength{\fboxsep}{4pt}%
    \colorbox{TakeawayGray}{%
        \parbox{\dimexpr\columnwidth-2\fboxsep\relax}{%
            \small\textbf{Takeaway.} #1%
        }%
    }%
    \endgroup
    \par\smallskip
}

\subsection{Main Results: Overall Effectiveness (Q1)}
\label{sec:main_results}

\paragraph{End-task accuracy (Q1).}
Table~\ref{tab:main_math} compares CD-OPD with conventional training,
diagnostic selection controls, recent OPD methods, and methods that use
privileged reflection or modify the training trajectory. CD-OPD obtains the
highest student-model average, 34.4, exceeding full OPD by 6.7 points and the
strongest alternative, TRD \cite{jiang2026trd}, by 1.8 points. The advantage
is largest on AIME 2024/2025 and HMMT 2025--February, where long, branching
solutions provide more opportunities for one decision to affect many later
states. Failure filtering and local-KL selection provide smaller gains than
outcome-grounded root selection. The useful signal depends on \emph{which
decision changes the eventual outcome}, beyond failure status or disagreement
magnitude.

\begin{table*}[ht]
    \centering
    \setlength{\tabcolsep}{3.2pt}
    \renewcommand{\arraystretch}{1.06}
    \resizebox{\textwidth}{!}{
    \begin{tabular}{llrrrrrrrrr}
        \toprule
        Method & LLM
        & MATH-500 & AMC23 & AIME24 & AIME25
        & HMMT25-F & Olympiad & Minerva & GPQA-D & Avg. \\
        \midrule

        \rowcolor{ResultGroupGray}
        \multicolumn{11}{l}{
            \resultgroupsquare{ResultBlue}
            \textit{Reference and conventional training}
        } \\
        Base student
            & Qwen3-1.7B
            & 20.1 & 11.9 & 0.2 & 0.0
            & 0.3 & 7.8 & 9.7 & 11.2
            & 7.7 \\
        Frozen teacher
            & Qwen3-8B
            & 91.0 & 76.4 & 41.7 & 34.6
            & 31.8 & 57.8 & 55.2 & 42.2
            & 53.8 \\
        SeqKD
            & Qwen3-1.7B
            & 70.8 & 42.5 & 8.8 & 14.4
            & 10.6 & 31.4 & 32.0 & 19.8
            & 28.8 \\
        DistiLLM-2
            & Qwen3-1.7B
            & 65.7 & 39.4 & 8.1 & 9.7
            & 8.9 & 29.2 & 29.7 & 23.1
            & 26.7 \\
        GRPO
            & Qwen3-1.7B
            & 68.8 & 40.6 & 9.2 & 4.6
            & 9.8 & 29.9 & 29.5 & 27.9
            & 27.5 \\
        Full OPD
            & Qwen3-1.7B
            & 67.8 & 39.1 & 8.3 & 6.3
            & 10.1 & 30.1 & 29.8 & 30.1
            & 27.7 \\

        \midrule
        \rowcolor{ResultGroupGray}
        \multicolumn{11}{l}{
            \resultgroupsquare{ResultOrange}
            \textit{Diagnostic selection controls}
        } \\
        Failure-only OPD
            & Qwen3-1.7B
            & 69.4 & 40.3 & 9.6 & 7.8
            & 11.7 & 31.4 & 30.9 & 30.7
            & 29.0 \\
        Random-step OPD
            & Qwen3-1.7B
            & 63.5 & 37.0 & 7.0 & 5.1
            & 8.3 & 27.4 & 27.1 & 28.1
            & 25.4 \\
        Max-step-KL OPD
            & Qwen3-1.7B
            & 70.1 & 41.0 & 10.5 & 8.7
            & 12.6 & 32.4 & 31.7 & 31.6
            & 29.8 \\
        Earliest-high-KL OPD
            & Qwen3-1.7B
            & 69.6 & 40.7 & 10.1 & 8.2
            & 12.2 & 31.9 & 31.3 & 31.2
            & 29.4 \\

        \midrule
        \rowcolor{ResultGroupGray}
        \multicolumn{11}{l}{
            \resultgroupsquare{ResultGreen}
            \textit{Recent on-policy distillation methods}
        } \\
        Prefix OPD
            & Qwen3-1.7B
            & 68.1 & 40.6 & 10.6 & 11.5
            & 12.0 & 31.5 & 31.1 & 23.6
            & 28.6 \\
        EOPD
            & Qwen3-1.7B
            & 69.2 & 42.1 & 10.8 & 8.4
            & 12.9 & 31.0 & 30.8 & 31.7
            & 29.6 \\
        Veto
            & Qwen3-1.7B
            & 69.8 & 42.4 & 11.0 & 8.8
            & 13.2 & 31.5 & 31.2 & 31.8
            & 30.0 \\
        REOPOLD
            & Qwen3-1.7B
            & 70.7 & 43.0 & 11.8 & 9.7
            & 13.8 & 32.0 & 31.8 & 32.3
            & 30.6 \\
        ExOPD
            & Qwen3-1.7B
            & 71.2 & 43.4 & 12.1 & 10.0
            & 14.1 & 32.5 & 32.2 & 32.6
            & 31.0 \\
        TIP
            & Qwen3-1.7B
            & 70.4 & 42.6 & 11.5 & 9.4
            & 13.5 & 31.9 & 31.5 & 32.0
            & 30.4 \\
        TOPD
            & Qwen3-1.7B
            & 71.6 & 43.5 & 12.8 & 10.6
            & 14.3 & 32.8 & 32.4 & 32.7
            & 31.3 \\
        FiRe-OPD
            & Qwen3-1.7B
            & 72.2 & 44.0 & 13.1 & 10.9
            & 14.8 & 33.3 & 32.9 & 33.0
            & 31.8 \\
        ReNIO
            & Qwen3-1.7B
            & 71.4 & 43.4 & 12.4 & 10.3
            & 14.5 & 32.7 & 32.5 & 32.8
            & 31.3 \\
        TrOPD
            & Qwen3-1.7B
            & 72.7 & 44.2 & 13.5 & 11.3
            & 15.0 & 33.5 & 33.1 & 33.4
            & 32.1 \\

        \midrule
        \rowcolor{ResultGroupGray}
        \multicolumn{11}{l}{
            \resultgroupsquare{ResultPurple}
            \textit{Privileged or trajectory-changing comparisons}
        } \\
        ROSD (privileged)
            & Qwen3-1.7B
            & 71.0 & 42.9 & 12.1 & 10.0
            & 14.2 & 32.6 & 32.2 & 32.1
            & 30.9 \\
        TRD (trajectory refinement)
            & Qwen3-1.7B
            & 73.2 & 44.8 & 14.0 & 11.8
            & 15.6 & 34.0 & 33.7 & 33.8
            & 32.6 \\

        \midrule
        \rowcolor{ResultOursGray}
        \textbf{CD-OPD (ours)}
            & \textbf{Qwen3-1.7B}
            & \resultgain{75.1}{+1.9}
            & \resultgain{46.2}{+1.4}
            & \resultgain{16.1}{+2.1}
            & \resultgain{13.9}{+2.1}
            & \resultgain{17.8}{+2.2}
            & \resultgain{35.7}{+1.7}
            & \resultgain{35.0}{+1.3}
            & \resultgain{35.2}{+1.4}
            & \resultgain{34.4}{+1.8} \\
        \bottomrule
    \end{tabular}
    }
    \caption{
        Mathematical reasoning under the matched
        Qwen3-1.7B-Base/Qwen3-8B protocol.
        All metrics are Avg@16 accuracy (\%); the final column is
        the unweighted benchmark average.
        Bold denotes the best student method. The frozen teacher is
        included only as a reference and excluded from ranking.
        Full OPD, TRD, and CD-OPD are three-seed means; the remaining
        trained baselines are matched single-seed reproductions.
        Gray annotations at the lower right of each CD-OPD result
        report its gain over TRD, the strongest non-CD-OPD student
        baseline.
    }
    \label{tab:main_math}
\end{table*}

\resulttakeaway{CD-OPD helps most when one decision can shape many later
states. This identifies the consequential decision as the appropriate unit of
supervision for a propagated loss shadow.}

\subsection{Efficiency and Generalization (Q2)}
\label{sec:efficiency_generalization}

\paragraph{Efficiency and transfer (Q2).}
Table~\ref{tab:main_transfer} jointly tests domain transfer, resource use, and
backbone transfer. On code, CD-OPD improves average pass@1/pass@16 by
5.3/4.3 points over full OPD and 2.2/1.7 points over TRD. It uses only
0.49$\times$ the teacher-processed tokens and 0.73$\times$ the total training
FLOPs of full OPD after charging all calibration and counterfactual costs.
The advantage also persists for Qwen3-4B and
DeepSeek-R1-Distill-Qwen-1.5B, where CD-OPD exceeds the strongest included
competitor by 2.5 mathematical-average points in both settings. Across these
settings, causal de-duplication improves mathematics and code while reducing
the end-to-end supervision budget.

The resource pattern also distinguishes CD-OPD from trajectory refinement.
TRD improves accuracy while processing more teacher tokens than full OPD;
CD-OPD attains larger gains with fewer teacher-scored states. The totals
include calibration and counterfactual rollouts, so the savings reflect
avoided suffix supervision after every auxiliary cost is charged. The same
method ordering on both transfer backbones further shows that the allocation
rule generalizes across student sizes and initializations.

\begin{table}[t]
    \centering
    \setlength{\tabcolsep}{2.8pt}
    \renewcommand{\arraystretch}{1.04}
    \resizebox{\columnwidth}{!}{
    \begin{tabular}{llrrrrr}
        \toprule
        Student & Method & Math & Code@1 & Code@16
        & Tea.$\downarrow$ & FLOPs$\downarrow$ \\
        \midrule
        \multirow{3}{*}{Qwen3-1.7B}
        & Full OPD & 27.7 & 52.9 & 75.1 & 1.00 & 1.00 \\
        & TRD & 32.6 & 56.0 & 77.7 & 1.34 & 1.28 \\
        & \textbf{CD-OPD} & \textbf{34.4} & \textbf{58.2}
        & \textbf{79.4} & \textbf{0.49} & \textbf{0.73} \\
        \midrule
        \multirow{2}{*}{Qwen3-4B}
        & FiRe-OPD & 43.9 & 61.5 & 81.2 & 0.89 & 0.96 \\
        & \textbf{CD-OPD} & \textbf{46.4} & \textbf{63.9}
        & \textbf{83.1} & \textbf{0.52} & \textbf{0.76} \\
        \midrule
        \multirow{2}{*}{DS-R1-1.5B}
        & TrOPD & 44.0 & 37.0 & 59.7 & 1.18 & 1.10 \\
        & \textbf{CD-OPD} & \textbf{46.5} & \textbf{39.4}
        & \textbf{62.4} & \textbf{0.51} & \textbf{0.75} \\
        \bottomrule
    \end{tabular}}
    \caption{Efficiency and transfer summary. Math is the eight-benchmark
    Avg@16 average; Code@1/16 average the three code benchmarks. Teacher
    tokens and FLOPs are normalized to full OPD within each backbone.
    Calibration is included. Appendix~\ref{app:supp_full_transfer} reports
    all baselines and benchmark-level code results.}
    \label{tab:main_transfer}
\end{table}

\resulttakeaway{Targeting fewer outcome-relevant states improves transfer and
reduces end-to-end supervision cost across backbones, coupling accuracy gains
with greater efficiency.}

\subsection{Causal De-duplication Mechanism (Q3)}
\label{sec:mechanism}

\paragraph{Causal-shadow evidence (Q3).}
Across three domains, an empirical root removes 41.6\% of future divergence
versus 21.5\% for the maximum-KL step; many suffix losses are therefore
propagated effects.

\begin{figure}[t]
    \centering
    \includegraphics[width=\columnwidth]
        {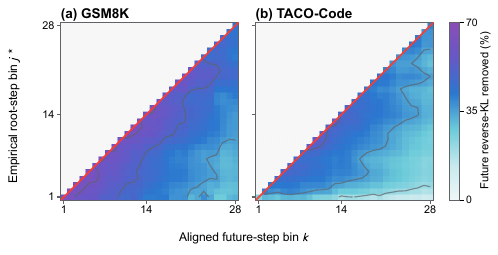}
    \caption{
        \textbf{Causal shadows in two representative domains.}
        Repairing an empirical root removes divergence across many later
        steps in both math and code, extending well beyond the red diagonal.
        The three-domain view appears in Appendix~\ref{app:causal_shadow_interventions}.
    }
    \label{fig:causal_shadow_main}
\end{figure}
\begin{figure}[t]
    \centering
    \includegraphics[width=0.94\columnwidth]
        {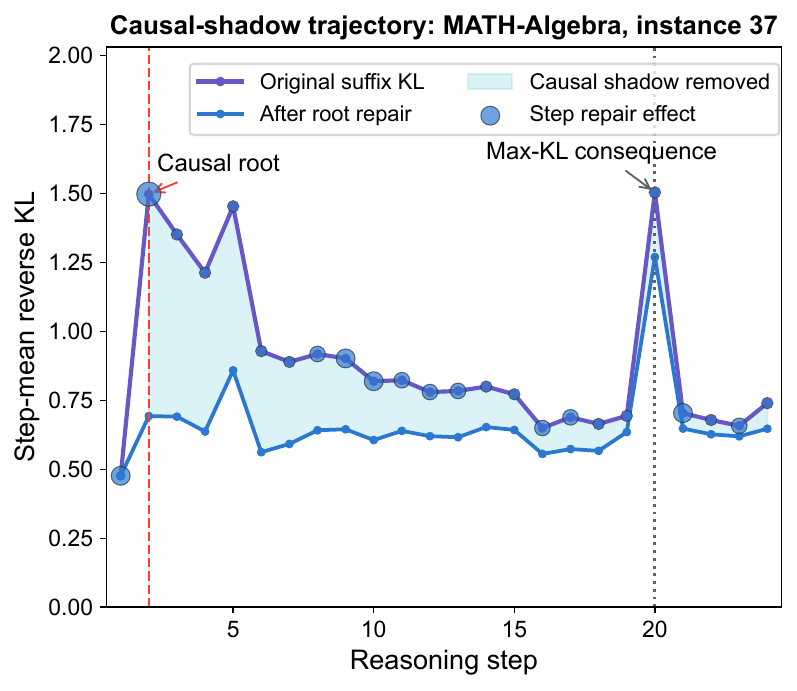}
    \caption{
        \textbf{Measured causal-root trajectory.}
        Repairing the early root removes a broad suffix shadow, whereas the
        delayed maximum-KL step has no beneficial terminal effect.
    }
    \label{fig:causal_root_example}
\end{figure}

\paragraph{Trajectory example.}
At step~2 in Figure~\ref{fig:causal_root_example}, the root repair removes
27.1\% of suffix KL and adds 36.6 success points; the maximum-KL step
18 positions later has an effect of $-6.6$.

\paragraph{Can the learned selector recover consequential roots?}
The amortized selector obtains a held-out Spearman correlation of 0.47,
top-1 root agreement of 56.8\%, and positive-root AUROC of 0.76. Step KL
reaches only 0.21 correlation and 31.6\% agreement. Moreover, positive repair
credit is concentrated (normalized entropy 0.31), so the selector usually
separates a small set of consequential decisions from many weak candidates.
Combined with the intervention result above, this
explains why local-divergence controls improve over random selection yet
remain below CD-OPD: large losses identify visible symptoms; repair effects
identify decisions that govern the suffix. Round-wise diagnostics,
the complete causal-root benchmark, and the intervention protocol and results
appear in Appendices~\ref{app:supp_diagnostics},
\ref{app:causal_root_atlas}, \ref{app:causal_shadow_protocol}, and
\ref{app:causal_shadow_interventions}.

These diagnostics explain why sparse supervision alone is insufficient.
Random-step and local-KL controls are equally selective but lack
outcome-linked credit. Repair effects assign a propagated suffix to the
decision that changes its outcome, while the positive-score gate skips
trajectories without a credible target. This links the efficiency gain to
causal selection beyond a generic reduction in updates.

\resulttakeaway{Repair effects collapse many downstream symptoms onto a small
set of causal roots. Local KL primarily ranks visible errors; interventions
reveal the decisions that govern them.}

\FloatBarrier

\subsection{Reliability and Applicability (Q4)}
\label{sec:reliability_applicability}

\paragraph{Statistical and resource controls (Q4).}
Table~\ref{tab:main_reliability} summarizes the strongest controls. Across
three seeds, the gains over TRD remain significant after Holm correction.
When every method is limited to CD-OPD's measured teacher-token or FLOP
budget, CD-OPD retains a 4.2--6.2 point advantage over the best matched
control.

\begin{center}
\begin{minipage}{\columnwidth}
    \centering
    \small
    \renewcommand{\arraystretch}{1.07}
    \begin{tabular*}{\columnwidth}{@{\extracolsep{\fill}}lcc@{}}
        \toprule
        Control & Math $\Delta$ & Code $\Delta$ \\
        \midrule
        Three-seed, vs. TRD
        & $+1.8\ [1.1,2.5]$ & $+2.2\ [1.4,3.0]$ \\
        Equal teacher tokens & $+6.2$ & $+5.1$ \\
        Equal total FLOPs & $+4.8$ & $+4.2$ \\
        \bottomrule
    \end{tabular*}
    \captionof{table}{Reliability under statistical and budget controls.
    Entries are CD-OPD gains in percentage points over the strongest matched
    control (TRD in every row); brackets are paired-bootstrap 95\% CIs.
    Holm-adjusted $p$ values for the first row are $2.4\times10^{-3}$ and
    $3.6\times10^{-3}$; budget-matched rows are single-seed results.}
    \label{tab:main_reliability}
\end{minipage}
\end{center}

The empirical \textsc{BranchChain} study complements these results: the gain
grows with horizon and branching and falls with recoverability. The evidence
is strongest for long trajectories in which a small number of
decisions cast persistent downstream shadows. Appendices~
\ref{app:supp_reliability}--\ref{app:supp_variants} and
\ref{app:task_structure_map} provide the complete tests and task map.

Paired analysis establishes question-level consistency, and budget matching
removes extra teacher processing and compute as explanations. The task map
independently shows larger gains when one decision influences many later
states and smaller gains under easy recovery or multiple independent errors.
Together, these controls identify concentrated and persistent repair effects
as CD-OPD's most favorable regime.

\resulttakeaway{The gains survive statistical and budget matching and peak
where causal shadows should be longest, aligning the observed benefit with
the causal-de-duplication explanation.}

\section{Conclusion}
\label{sec:conclusion}

Long-form on-policy distillation can mistake the downstream consequences of
one consequential decision for many independent learning signals, leading to
redundant supervision. We introduced CD-OPD to separate causal sources from
their propagated effects by using outcome-grounded repairs for credit
assignment and applying standard distillation only at the selected original
student state. Consistent gains across mathematical reasoning, code
generation, backbone settings, and matched resource budgets show that
downstream impact can guide supervision more effectively than local
disagreement alone. These findings favor treating student-generated reasoning
trajectories as structured decision processes whose token losses are causally
linked. Future work can extend causal de-duplication to longer horizons and
adaptive reward feedback \citep{Huang2026RealTimeAR}.

\FloatBarrier
\begin{small}
\bibliography{references}
\end{small}

\clearpage
\input{appendix}

\FloatBarrier
\makeatletter
\@dblfptop=0pt
\@dblfpsep=12pt
\@dblfpbot=0pt plus 1fil
\makeatother
\input{supplementary_results}

\end{document}

%% file: appendix.tex
\appendix

\input{appendix_contents}

\section{Technical Details}
\label{app:technical_details}

\subsection{Exact Protocol and Counterfactual Construction}
\label{app:exact_protocol}

\paragraph{Round scheduling.}\label{app:round_scheduling}

Round $r$ begins from parameters $\theta_r$. We create a read-only rollout snapshot $\bar\pi_r=\pi_{\theta_r}$ and do not update the student while collecting either branch of Figure~\ref{fig:cd_opd_pipeline}. Calibration prompts and training prompts are disjoint within a round. Calibration prompts are sampled without replacement until exactly $N_{\mathrm{cal}}=256$ failed trajectories have been collected. The training buffer is then generated from the remaining round prompts with the same snapshot. After both buffers and all step features have been cached, the trainable student is initialized at $\theta_r$ and makes one shuffled optimization pass over the training buffer. All buffers and the fitted $\bm w_r$ are discarded before round $r+1$.

This protocol fixes the occupancy distribution used by the counterfactual labels, the linear predictor, and root selection to the same policy $\bar\pi_r$. Parameter updates within the round do not trigger new rollouts or scorer refits.

\paragraph{Step segmentation and deterministic teacher repair.}
\label{app:segmentation}

Segmentation is performed on generated tokens. Starting at the first generated token, a step ends at the first token whose decoded string contains a newline character. The boundary token belongs to the step it terminates. A group that decodes entirely to whitespace is merged into the preceding nonempty step; leading whitespace is merged into the first nonempty step. End-of-sequence or the trajectory length limit closes the final step. This rule produces contiguous, nonoverlapping token sets $I_1,\ldots,I_m$ whose union is $\{1,\ldots,L\}$. The same rule is used for every dataset in the main experiments.

For step $j$, the teacher is conditioned on the complete input and the original student prefix $(x,p_j)$. Greedy decoding selects the largest-logit token at every position, with vocabulary-index order breaking exact ties. The replacement $\widetilde u_j$ ends after the first generated token containing a newline, after an end-of-sequence token, or after 128 generated tokens, whichever occurs first. No teacher sampling, rejection sampling, or verifier-guided regeneration is used. If $\widetilde u_j$ is token-identical to $u_j$, its estimated repair effect is still computed and is typically zero.

\paragraph{Shared-Gumbel continuation coupling.}\label{app:coupling}

For Monte Carlo pair $k$, draw independent standard Gumbel variables
$g_{k,q,v}\sim\operatorname{Gumbel}(0,1)$ for continuation position $q$ and vocabulary item $v$. The same array $\{g_{k,q,v}\}_{q,v}$ is used for the original condition $a=u_j$ and the repaired condition $a=\widetilde u_j$. With continuation temperature $\tau_{\mathrm{cont}}=0.7$, token $q$ in branch $a$ is
\begin{equation}
    z^{a}_{k,q}
    =
    \arg\max_{v\in\mathcal V}
    \left[
        \frac{
            \log \pi_{\theta_r}\!\left(
                v\mid x,p_j\oplus a,z^{a}_{k,<q}
            \right)
        }{\tau_{\mathrm{cont}}}
        +g_{k,q,v}
    \right].
\label{eq:shared_gumbel}
\end{equation}
The two branches generally develop different histories, but Equation~\eqref{eq:shared_gumbel} preserves the correct temperature-scaled marginal distribution for each branch while positively coupling decisions made at the same continuation position.

A branch terminates immediately upon generating end-of-sequence and otherwise stops after 256 continuation tokens. If one branch terminates first, the other continues with the unused Gumbel variables at subsequent positions; no padding tokens are passed through the model. A length-truncated trajectory is sent to the verifier as generated and receives reward zero when no valid final answer can be extracted. Different Monte Carlo pairs use independent Gumbel arrays. The two complete trajectories in Equation~\eqref{eq:mc_effect} are therefore
\begin{align}
    \tau^{\mathrm{orig}}_{r,j,k}
    &=
    p_j\oplus u_j\oplus z^{u_j}_{k,1:Q^{\mathrm{orig}}_{j,k}},\\
    \tau^{\mathrm{rep}}_{r,j,k}
    &=
    p_j\oplus\widetilde u_j
    \oplus z^{\widetilde u_j}_{k,1:Q^{\mathrm{rep}}_{j,k}},
\end{align}
where each $Q$ is the realized branch length in $\{1,\ldots,256\}$, or zero if the conditioning prefix already ends the sequence.

\paragraph{Verifier and candidate set.}\label{app:verifier}

The verifier extracts the final answer from the completed sequence and returns one if and only if it matches the task answer under the benchmark's deterministic normalization; otherwise it returns zero. Calibration is performed only on trajectories with $R(x,y)=0$. Every nonempty step is a candidate, including the final step. We do not prefilter candidates by local KL, position, teacher confidence, or a separate error detector.

\subsection{Finite-Sample Root Analysis}
\label{app:finite_sample}

For a fixed failed trajectory and round, write
\begin{equation}
    \Delta_{j,k}
    =
    R(x,\tau^{\mathrm{rep}}_{r,j,k})
    -
    R(x,\tau^{\mathrm{orig}}_{r,j,k})
    \in[-1,1].
\end{equation}
Pairs are independent across $k$, and $\mathbb E[\Delta_{j,k}]=c_{r,j}$ because both coupled branches have the required student-continuation marginals.

\begin{proposition}[Uniform Monte Carlo concentration]
\label{prop:mc_concentration}
For a trajectory with $m$ candidate steps, suppose that each step uses $M$ independent continuation pairs. For any $\delta\in(0,1)$, with probability at least $1-\delta$,
\begin{equation}
    \max_{1\leq j\leq m}
    \left|
        \widehat c^{\mathrm{MC}}_{r,j}-c_{r,j}
    \right|
    \leq
    \epsilon_{\mathrm{MC}}(m,M,\delta)
    :=
    \sqrt{\frac{2\log(2m/\delta)}{M}}.
\label{eq:mc_uniform_bound}
\end{equation}
\end{proposition}

\begin{proof}
For fixed $j$, the variables $\Delta_{j,k}$ are independent and lie in an interval of width two. Hoeffding's inequality gives
\[
    \Pr\!\left(
        \left|\widehat c^{\mathrm{MC}}_{r,j}-c_{r,j}\right|
        \geq\epsilon
    \right)
    \leq
    2\exp\!\left(-\frac{M\epsilon^2}{2}\right).
\]
A union bound over $m$ steps and setting the right-hand side to $\delta$ yields Equation~\eqref{eq:mc_uniform_bound}.
\end{proof}

The predictor introduces an additional approximation error that is distinct from Monte Carlo error. The next statement makes the required condition explicit.

\begin{proposition}[Conditional recovery by the amortized selector]
\label{prop:conditional_recovery}
Let $j^\star=\arg\max_j c_{r,j}$, let $\widehat j=\arg\max_j s_{r,j}$, and suppose that on the trajectory
\begin{equation}
    \max_j
    \left|
        s_{r,j}-\widehat c^{\mathrm{MC}}_{r,j}
    \right|
    \leq\eta_r.
\label{eq:predictor_error}
\end{equation}
On the event in Proposition~\ref{prop:mc_concentration}, define
$\rho_r=\eta_r+\epsilon_{\mathrm{MC}}(m,M,\delta)$. Then
\begin{equation}
    c_{r,\widehat j}
    \geq
    c_{r,j^\star}-2\rho_r.
\label{eq:root_regret}
\end{equation}
Moreover, if
\begin{equation}
    c_{r,j^\star}
    -
    \max_{j\neq j^\star}c_{r,j}
    >
    2\rho_r,
\label{eq:margin_condition}
\end{equation}
then $\widehat j=j^\star$. If Equation~\eqref{eq:margin_condition} holds and $c_{r,j^\star}>\rho_r$, the positive-score gate in Equation~\eqref{eq:root_selection} also accepts the recovered root.
\end{proposition}

\begin{proof}
Equations~\eqref{eq:mc_uniform_bound} and~\eqref{eq:predictor_error} imply
$\max_j|s_{r,j}-c_{r,j}|\leq\rho_r$. Since
$s_{r,\widehat j}\geq s_{r,j^\star}$,
\[
    c_{r,\widehat j}
    \geq s_{r,\widehat j}-\rho_r
    \geq s_{r,j^\star}-\rho_r
    \geq c_{r,j^\star}-2\rho_r,
\]
which proves Equation~\eqref{eq:root_regret}. If $\widehat j\neq j^\star$, the same uniform bound implies
$s_{r,j^\star}-s_{r,\widehat j}
>
c_{r,j^\star}-c_{r,\widehat j}-2\rho_r>0$
under Equation~\eqref{eq:margin_condition}, contradicting the definition of $\widehat j$. Finally,
$s_{r,j^\star}\geq c_{r,j^\star}-\rho_r>0$, so the gate accepts.
\end{proof}

Proposition~\ref{prop:conditional_recovery} is conditional on the
trajectory-level predictor error $\eta_r$ and does not turn the linear fit
into a distribution-free generalization guarantee. We estimate this error and
top-1 recovery on held-out calibration trajectories from the same snapshot.
Proposition~\ref{prop:mc_concentration} gives a worst-case bound that does not
capture coupling benefits; empirical variance measures the effect of
shared-Gumbel pairing.

Learning from imperfect signals also arises in noisy-label settings, where
methods identify informative examples, model the causes of label corruption,
or study how loss variance affects robustness
\citep{lin2023cs,lin2024learning,lin2026we}. Other selection targets include
preference pairs, parameter directions, and visual feature channels
\citep{huang2025adaptive,xiao2026not,qiao2026zero}.

Likelihood-free inference also amortizes parameter estimation or posterior
approximation by learning from simulated data
\citep{zhang2025dimensionreduced,zhang2025likelihoodfree}.

\subsection{Complexity and Resource Accounting}
\label{app:complexity}

Let $\bar m_{\mathrm{cal}}$ be the average number of steps in a failed calibration trajectory, $d$ the hidden-state dimension, $C_{\mathrm{tea\text{-}step}}$ the average cost of one teacher replacement including its prefix, and $C_{\mathrm{stu\text{-}cont}}(H)$ the average cost of a student continuation capped at $H=256$ tokens. The additional calibration cost per round is
\begin{equation}
    O\!\left(
        N_{\mathrm{cal}}\bar m_{\mathrm{cal}}
        \left[
            C_{\mathrm{tea\text{-}step}}
            +
            2M C_{\mathrm{stu\text{-}cont}}(H)
        \right]
        +
        n_r(d+1)^2
    \right),
\label{eq:calibration_complexity}
\end{equation}
where $n_r=N_{\mathrm{cal}}\bar m_{\mathrm{cal}}$ is the number of regression rows and the final term is the thin-SVD cost when $n_r\geq d+1$. Equation~\eqref{eq:calibration_complexity} is incurred once per round and includes both counterfactual branches.

For $N_{\mathrm{train}}$ cached training trajectories with average
$\bar m_{\mathrm{train}}$ steps, scoring costs
$O(N_{\mathrm{train}}\bar m_{\mathrm{train}}d)$. For each accepted trajectory,
let $P_{\widehat j}$ be the original prefix length before the selected step.
Computing teacher logits processes the prefix and selected step, for a total of
$P_{\widehat j}+|I_{\widehat j}|$ tokens. The corresponding full-OPD teacher
cost processes all $L$ trajectory tokens.

We log resource usage from the following exact counters:
\begin{align}
    T_{\mathrm{tea}}^{\mathrm{repair}}
    &=
    \sum_{i=1}^{N_{\mathrm{cal}}}
    \sum_{j=1}^{m_i}
    \left(P_{i,j}+|\widetilde u_{i,j}|\right),\\
    T_{\mathrm{stu}}^{\mathrm{cf}}
    &=
    \sum_{i=1}^{N_{\mathrm{cal}}}
    \sum_{j=1}^{m_i}
    \sum_{k=1}^{M}
    \left(
        Q^{\mathrm{orig}}_{i,j,k}
        +
        Q^{\mathrm{rep}}_{i,j,k}
    \right),\\
    T_{\mathrm{tea}}^{\mathrm{OPD}}
    &=
    \sum_{y\in\mathcal B_r^{\mathrm{train}}}
    g_r(y)
    \left(P_{\widehat j(y)}+|I_{\widehat j(y)}|\right).
\end{align}
$T_{\mathrm{tea}}^{\mathrm{repair}}$ counts teacher-processed prefix and generated tokens, $T_{\mathrm{stu}}^{\mathrm{cf}}$ counts all additional counterfactual student tokens, and $T_{\mathrm{tea}}^{\mathrm{OPD}}$ counts teacher-processed tokens used by the optimization loss. End-to-end resource comparisons sum these counters with ordinary student rollout and backward tokens and report measured accelerator FLOPs, wall-clock time, peak memory, average $m_i$, and the accepted-trajectory fraction. Calibration is never excluded from CD-OPD's total cost.

\subsection{Method Implementation Details}
\label{app:implementation}

\paragraph{Round and rollout.}
The snapshot is frozen once per round. Student rollouts use temperature $0.7$,
top-$p=1$, and no top-$k$ truncation. Default response-length limits are
specified in Appendix~\ref{app:backbones_implementation}; the 768-token limit
is used only by the causal-shadow probe. We collect exactly 256
failures without replacement and exclude their prompts from training.

\paragraph{Counterfactual generation.}
Every nonempty newline-delimited step is a candidate. Teacher repairs are greedy and stop at newline, end-of-sequence, or 128 tokens. Student continuations use shared-Gumbel sampling at temperature $0.7$ with $M=2$ pairs and stop at end-of-sequence or 256 tokens. The deterministic verifier assigns zero to missing or invalid answers.

\paragraph{Prediction.}
We normalize the final-block hidden state at the step's last token with $\epsilon_{\mathrm{num}}=10^{-12}$ and append a bias. A float64 thin SVD discards singular values below $10^{-6}$ of the largest and returns the retained system's minimum-norm solution. The scorer is refit from scratch every round.

\paragraph{Optimization.}
The earliest maximizer of $s_{r,j}$ is used only when its score is positive. We apply token-mean reverse KL at temperature $1$ on that original step and skip successful trajectories. The student makes one shuffled buffer pass; optimizer, learning rate, batch-token budget, and parameterization match full OPD.

The segmentation sensitivity study replaces the newline parser with contiguous 32-token chunks while leaving every other setting unchanged. The Monte Carlo sensitivity study uses $M\in\{1,2,4,8\}$ and changes only the number of independent shared-Gumbel pairs. These variants are not used to define the main method.

Before each round's student updates, held-out calibration prompts report the positive-root rate, top-1 positive-effect mass, positive-effect entropy, effect mean absolute error, Spearman correlation, and top-1 root agreement.

\section{Experimental Details}
\label{app:experimental_details}

\subsection{Preliminary Study Protocol}
\label{app:preliminary}

\paragraph{Probe construction.}

The study uses 1,620 verified-correct, step-delimited student rollouts:
620 from \textsc{BranchChain}, 540 from GSM8K, and 460 from MATH-Algebra.
For each rollout, we select one parseable intermediate step and make exactly
one syntactically valid but semantically incorrect edit. The edit changes an
operator, operand, sign, or inequality while leaving the shared preceding
prefix untouched. The same frozen student completes the original and corrupted
branches, and a frozen teacher measures the ordinary step-mean reverse-KL loss
at corresponding suffix offsets. The probe uses no teacher-generated repair,
effect predictor, root selection, or parameter update.

Let $h=0$ denote the edited step and let $H$ be the number of scored suffix
offsets. For clean- and corrupted-branch losses
$\ell_h^{\mathrm{clean}}$ and $\ell_h^{\mathrm{err}}$, respectively, the
positive excess divergence is
\begin{equation}
    \Delta\ell_h
    =
    \left[
        \ell_h^{\mathrm{err}}-\ell_h^{\mathrm{clean}}
    \right]_+ .
\label{eq:prelim_excess_loss}
\end{equation}
We measure its cumulative propagation with
\begin{equation}
    A_{\mathrm{loss}}
    =
    \frac{\sum_{h=0}^{H-1}\Delta\ell_h}
         {\Delta\ell_0+\epsilon},
\label{eq:prelim_loss_multiplier}
\end{equation}
where $\epsilon>0$ is a numerical stabilizer. A value near one indicates that
the induced loss is concentrated at the edited step; larger values indicate
substantial downstream propagation. The corresponding distillation-shadow
length is
\begin{equation}
    S_\tau
    =
    \sum_{h=0}^{H-1}
    \mathbb I[\Delta\ell_h>\tau],
    \qquad \tau=0.16.
\label{eq:prelim_shadow_length}
\end{equation}

\paragraph{Gradient diversity and matched control.}

For each elevated suffix step, we record its loss gradient without applying an
optimizer update and normalize it to unit length. Given normalized gradients
$\{\bar{\bm g}_1,\ldots,\bar{\bm g}_{S_\tau}\}$, define their Gram matrix by
$G_{ij}=\bar{\bm g}_i^\top\bar{\bm g}_j$. Its participation-ratio rank is
\begin{equation}
    r_{\mathrm{eff}}(G)
    =
    \frac{\operatorname{tr}(G)^2}
         {\operatorname{tr}(G^2)}.
\label{eq:prelim_effective_rank}
\end{equation}
The rank approaches $S_\tau$ for mutually orthogonal gradients and one for
fully redundant gradients. We report both $r_{\mathrm{eff}}$ and its
length-normalized form $r_{\mathrm{eff}}/S_\tau$. The control for each probe is
a set of $S_\tau$ high-loss steps matched by loss and position but drawn from
distinct trajectories, so its members do not share the injected mistake.

Interventions on input evidence have also been used to study visual
grounding and to identify influential survey questions in language-model
analysis \citep{xiao2026rethinking,xiao2026staying,qiao2026multiple,qiao2025longitudinal}.

\subsection{Benchmarks and Metrics}
\label{app:benchmarks_metrics}

\paragraph{Training and development data.}
For mathematical reasoning, we select 31,744 English,
verifier-compatible problems from OpenThoughts3-Math
\cite{guha2025openthoughts}. We reserve 1,024 problems for development
and divide the remaining 30,720 prompts into four disjoint
round-specific shards of 7,680 prompts. A prompt is used in only one
training round. For code generation, we use the 25,433-problem TACO
training split \cite{li2023taco}, reserve 1,000 problems for
development, and divide the remainder approximately equally among four
rounds. Every method within a comparison track uses the same prompt
partitions.

To reduce post-training contamination, we match normalized question
text, code signatures, and test descriptions against all evaluation
sets. We apply exact normalized-string matching, 13-gram MinHash
matching with Jaccard similarity above 0.8, and embedding retrieval
followed by manual inspection for pairs with cosine similarity above
0.95. This procedure controls contamination introduced by our
post-training data; it cannot identify examples that may have appeared
in the original pretraining corpora.

\paragraph{Causal-shadow probe.}
The empirical probe contains 1,620 verified-correct, step-delimited
rollouts: 620 from \textsc{BranchChain}, 540 from GSM8K, and 460 from
MATH-Algebra. It injects one syntactically valid but semantically
incorrect intermediate-step edit and lets the same frozen student
complete the clean and corrupted branches. No parameters are updated,
and the CD-OPD repair predictor is not used. Appendix~\ref{app:preliminary}
defines suffix-loss amplification, shadow length, effective rank,
matched controls, and the complete probe construction;
Appendix~\ref{app:preliminary_results} reports the corresponding
self-recovery and propagation results.

\paragraph{Evaluation sets and verifiers.}
The mathematics suite contains MATH-500 \cite{hendrycks2021math}, AMC
2023, AIME 2024, AIME 2025, HMMT 2025--February, the English text-only
mathematics subset of OlympiadBench \cite{he2024olympiadbench}, Minerva
Math \cite{lewkowycz2022minerva}, and GPQA-Diamond
\cite{rein2024gpqa}. The verifier first extracts a final
\texttt{\textbackslash boxed\{\}} expression and otherwise uses the
final explicit answer span. Integers and rationals are normalized
exactly; algebraic expressions are compared using symbolic
simplification with a numerical fallback. GPQA-Diamond uses exact
multiple-choice matching.

HumanEval+ and MBPP+ are evaluated with the official EvalPlus harness
\cite{liu2023evalplus}. LiveCodeBench uses the code-generation scenario
of release v6 \cite{jain2024livecodebench}. Programs run in a
network-disabled sandbox with fixed time and memory limits. Compilation
failures, timeouts, invalid formats, and missing final programs receive
zero reward.

\paragraph{Task metrics and decoding.}
For a test set of $N$ questions and $K=16$ independent responses per
question, we compute
\begin{align}
    \operatorname{Avg@}K
    &=
    \frac{1}{NK}
    \sum_{q=1}^{N}\sum_{i=1}^{K}
    V\!\left(y_q^{(i)}\right),\\
    \operatorname{Pass@}K
    &=
    \frac{1}{N}
    \sum_{q=1}^{N}
    \mathbb I\!\left[
        \max_{1\leq i\leq K}V\!\left(y_q^{(i)}\right)=1
    \right],
\end{align}
where $V$ is the deterministic task verifier. We also report Greedy@1.
For code, if $c$ of $n$ samples pass, the pass@$k$ estimator is
\begin{equation}
    \widehat{\operatorname{pass@}k}
    =
    1-\frac{\binom{n-c}{k}}{\binom{n}{k}}.
\end{equation}
All sampled mathematics and code metrics use the same 16 responses per
question. Sampled evaluation uses temperature
$0.7$, top-$p=0.95$, no top-$k$ truncation, and maximum generation
lengths of 8,192 tokens for mathematics and 4,096 for code. All methods
share question-level generation seeds, and test sets are never used for
checkpoint or hyperparameter selection.

\paragraph{Causal and predictor metrics.}
For positive repair-effect estimates, define
\begin{equation}
    p_j
    =
    \frac{[\widehat c_j]_+}
         {\sum_{k=1}^{m}[\widehat c_k]_+ + \epsilon}.
\end{equation}
We report the positive-root rate
$\Pr(\max_j\widehat c_j>0)$, top-1 positive-effect mass
$\max_j[\widehat c_j]_+/(\sum_k[\widehat c_k]_++\epsilon)$, and
normalized effect entropy
$-\sum_jp_j\log p_j/\log m$ (defined as zero for $m=1$).
Predictor quality is measured by effect MAE, Spearman correlation,
top-1 root agreement, positive-root AUROC, and NDCG. These metrics use
five-fold cross-fitting within each round's calibration data; the
production predictor is then refit on all calibration examples.

\paragraph{Resource metrics.}
We separately count ordinary student rollout tokens, counterfactual
student tokens, teacher tokens used to generate repairs,
teacher-processed prefix and selected-step tokens, student forward and
backward tokens, measured accelerator FLOPs, wall-clock time, and peak
allocated memory. Teacher accounting includes every required prefix,
newly generated token, and supervised token. CD-OPD totals always
include counterfactual calibration and predictor fitting; the exact
counters are given in Appendix~\ref{app:complexity}.

\subsection{Comparison Protocol}
\label{app:comparison_protocol}

\paragraph{Standard and diagnostic baselines.}
\emph{Base} evaluates the initial student and \emph{Teacher} the frozen
teacher under the same decoder. \emph{SeqKD} trains on greedy
teacher-generated trajectories \cite{kim2016sequence};
\emph{DistiLLM-2} is an off-policy distillation control
\cite{ko2025distillm2}; and \emph{GRPO} uses terminal verifier reward
without teacher logits \cite{shao2024deepseekmath}. \emph{Full OPD}
applies token-uniform reverse KL to every generated student token
\cite{agarwal2024gkd}, while \emph{failure-only full OPD} restricts the
same objective to failed trajectories.

Three one-step controls use the same failed trajectories and the same
number of supervised steps as CD-OPD. \emph{Random-step OPD} samples a
nonempty step uniformly; \emph{Max-KL OPD} selects the step with the
largest mean reverse KL; and \emph{Earliest-high-KL OPD} selects the
earliest member of the top 20\% by mean reverse KL. A verifier-provided
first-error oracle is reported only for \textsc{BranchChain}.

\paragraph{Recent methods.}
The recent-method block contains Prefix OPD \cite{zhang2026prefix},
EOPD \cite{jin2026entropy}, Veto \cite{jang2026veto}, REOPOLD
\cite{ko2026reopold}, ExOPD \cite{yang2026generalized}, TIP
\cite{xu2026tip}, TrOPD \cite{xing2026trust}, TOPD
\cite{jiang2026topd}, FiRe-OPD \cite{li2026fireopd}, and ReNIO
\cite{lin2026renio}. We use released implementations when available.
Method-specific scalar hyperparameters are selected from the authors'
reported ranges using at most three development configurations and one
fixed tuning seed; final runs use the selected configuration without
benchmark-specific retuning.

We distinguish two matched-protocol assignments. In the
\emph{common-occupancy track}, methods start from the same checkpoint
and consume trajectories from the same frozen round-$r$ student.
Prompts, trajectories, teacher, tokenizer, decoding noise, maximum
length, LoRA parameterization, and optimization budget are fixed;
selection-only methods use the same token-mean reverse-KL objective.
In the \emph{native-objective track}, methods retain their published
target reformulation, clipping, filtering, or weighting rule while
using the common backbone, prompts, and rollout buffer. Native-recipe
results that alter the checkpoint, warm start, data construction, or
rollout timing are reported separately from the matched-protocol tables.

TRD \cite{jiang2026trd} and ROSD \cite{zhao2026rosd} appear in a
separate trajectory-changing or privileged-information block. Their
refinement generations, reference-solution access, reflection calls,
and additional verifier calls are included in resource accounting.

\paragraph{CD-OPD variants and budget matching.}
On at most 500 failed trajectories per domain, CD-OPD-Oracle explicitly
estimates all step effects and selects the best empirical positive step.
This small-scale upper bound is omitted from scalability evaluations. We
also evaluate top-2 and all-positive root selection and a variant that
retains full OPD on successful trajectories.

Under \emph{equal rollouts}, methods receive the same round shards, four
trajectories per prompt, and the same four rollout snapshots. Under
\emph{equal teacher tokens}, full OPD, TRD, and CD-OPD stop at
CD-OPD's measured full-stream teacher-token budget. Under
\emph{equal total compute}, the same three methods stop at CD-OPD's
measured full-stream accelerator-FLOP budget. Prompt sampling, teacher inference,
counterfactual continuations, refinement calls, forward and backward
passes, and optimizer updates are all charged.

\paragraph{Statistical testing.}
Full OPD, TRD, and CD-OPD use three independent training seeds for the
primary inferential comparison; the broader matched baseline matrix uses
one training seed. Each checkpoint uses the same 16 evaluation seeds. We
report training-seed mean and standard deviation and question-level
bootstrap 95\% confidence intervals for the three core methods.
Pairwise comparisons use 10,000-sample paired bootstrap tests with
Holm--Bonferroni correction within each four-metric comparison family.
Predictor and repair-effect statistics are bootstrapped by trajectory.
Failed runs and trajectories without a positive repair effect remain in
aggregate statistics.

\subsection{Backbones and Implementation}
\label{app:backbones_implementation}

\paragraph{Model pairs.}
We use tokenizer-compatible Qwen3-1.7B-Base/Qwen3-8B and
Qwen3-4B-Base/Qwen3-8B pairs, and a
DeepSeek-R1-Distill-Qwen-1.5B/DeepSeek-R1-Distill-Qwen-7B pair. The complete mathematical comparison uses the
Qwen3-1.7B pair. The code experiment includes conventional baselines,
diagnostic controls with available code implementations, and the
strongest reproducible recent methods. The 4B and DeepSeek experiments
are backbone-transfer checks. Table~\ref{tab:main_transfer} reports the
compatible competitors available for these settings.

\paragraph{Common optimization.}
Common-protocol methods use LoRA rank 64, scaling factor 128, and
dropout 0.05 on the query, key, value, output, gate, up, and down
projections. AdamW uses $\beta_1=0.9$, $\beta_2=0.999$,
$\epsilon=10^{-8}$, peak learning rate $5\times10^{-6}$, weight decay
0.005, gradient clipping at 1.0, and 10\% linear warm-up followed by
cosine decay. The effective batch contains 128 trajectories, assembled
with per-device micro-batches and gradient accumulation. Training uses
bfloat16 and gradient checkpointing. KL methods use full-vocabulary
teacher and student distributions unless an approximation is intrinsic
to a reproduced method.

Each training prompt produces four trajectories. Rollouts use
temperature $0.7$, top-$p=1.0$, no top-$k$ truncation, and maximum
response lengths of 4,096 tokens for mathematics and 2,048 for code.
The 768-token cap is confined to the causal-shadow probe.
Within each of four rounds, disjoint calibration and training buffers
are generated from a frozen snapshot before any update; the student
makes one shuffled pass, after which buffers and predictors are
discarded.

\paragraph{CD-OPD defaults.}
Table~\ref{tab:cdopd_hparams} consolidates the method-specific settings;
Appendix~\ref{app:exact_protocol} gives the exact segmentation,
counterfactual construction, and numerical rules.

\begin{table}[t]
    \centering
    \small
    \setlength{\tabcolsep}{3pt}
    \begin{tabular}{p{0.53\columnwidth}p{0.38\columnwidth}}
        \hline
        Setting & Value \\
        \hline
        On-policy rounds & $4$ \\
        Calibration failures per round & $N_{\mathrm{cal}}=256$ \\
        Candidate set & all nonempty steps \\
        Continuation pairs per step & $M=2$ \\
        Teacher repair & greedy; $\leq128$ tokens \\
        Counterfactual continuation & shared Gumbel; $T=0.7$; $\leq256$ tokens \\
        Default segmentation & generated newlines \\
        Robustness segmentation & contiguous 32-token chunks \\
        Step representation & final-block state at step end \\
        Feature normalization & $\epsilon_{\mathrm{num}}=10^{-12}$; bias appended \\
        Predictor & minimum-norm linear regression \\
        Solver & float64 thin SVD; relative cutoff $10^{-6}$ \\
        Root & earliest positive-score maximizer \\
        Objective & token-mean reverse KL; $T=1$ \\
        Successful trajectories & skipped \\
        Buffer use & one pass; no replay \\
        \hline
    \end{tabular}
    \caption{Default CD-OPD hyperparameters.}
    \label{tab:cdopd_hparams}
\end{table}

\paragraph{Software, hardware, and timing.}
Rollouts use vLLM; teacher scoring, hidden-state extraction, and LoRA
optimization use PyTorch, Transformers, PEFT, and FlashAttention-2.
Teacher and student inference use bfloat16 with identical precision
within each backbone track. Primary Qwen3-1.7B and DeepSeek-1.5B runs
use one NVIDIA A100 40GB GPU with per-device batch size one and gradient
accumulation; Qwen3-4B uses two A100 40GB GPUs. Timing excludes model
downloads and one-time preprocessing but includes rollouts, teacher
inference, calibration, SVD fitting, optimization, synchronization, and
data movement. Peak memory is measured over the complete run.

\paragraph{Sensitivity analyses.}
We vary $N_{\mathrm{cal}}\in\{64,128,256,512\}$ and
$M\in\{1,2,4,8\}$; compare shared-Gumbel with independent continuation
noise; compare newline segmentation with contiguous 32-token chunks;
and test top-1, top-2, and all-positive root allocation, skipping versus
retaining successful trajectories, and fixed versus round-refitted
predictors.

\input{mechanism_causal_shadow_appendix}

\FloatBarrier
\section{Additional Experimental Results}
\label{app:supplementary_results}

\input{mechanism_causal_shadow_results}
\input{preliminary_results_appendix}

\input{mechanism_task_structure_map}
\input{mechanism_causal_root_atlas_appendix}

%% file: appendix_contents.tex
\definecolor{AppendixNavy}{HTML}{243B53}
\definecolor{AppendixBlue}{HTML}{4E79A7}
\definecolor{AppendixTint}{HTML}{EDF3F8}
\definecolor{AppendixMuted}{HTML}{6B7C8F}

\newcommand{\appendixcontentssection}[3]{%
  \par\vspace{0.8em}%
  \begingroup
  \setlength{\fboxsep}{6pt}%
  \noindent\colorbox{AppendixTint}{%
    \parbox{\dimexpr\linewidth-2\fboxsep\relax}{%
      \textcolor{AppendixNavy}{\large\bfseries #1\quad #2}%
      \hfill
      \textcolor{AppendixBlue}{\bfseries\pageref{#3}}%
    }%
  }%
  \endgroup
  \par\vspace{0.35em}%
}

\newcommand{\appendixcontentsentry}[3]{%
  \noindent
  \makebox[3.2em][l]{\textcolor{AppendixBlue}{\bfseries #1}}%
  \parbox[t]{\dimexpr\linewidth-5.1em\relax}{\raggedright #2}%
  \hfill
  \makebox[1.35em][r]{\textcolor{AppendixMuted}{#3}}%
  \par\vspace{0.28em}%
}

\twocolumn[{%

\begin{center}
  {\fontsize{20}{23}\selectfont\bfseries\textcolor{AppendixNavy}{Appendix}}
\end{center}

\vspace{0.15em}
\noindent\textcolor{AppendixBlue}{\rule{\textwidth}{1.2pt}}
\vspace{0.1em}

\begin{minipage}[t]{0.485\textwidth}
\small
\appendixcontentssection{A}{Technical Details}{app:technical_details}
\appendixcontentsentry{A.1}{Exact Protocol and Counterfactual Construction}{\pageref{app:exact_protocol}}
\appendixcontentsentry{A.2}{Finite-Sample Root Analysis}{\pageref{app:finite_sample}}
\appendixcontentsentry{A.3}{Complexity and Resource Accounting}{\pageref{app:complexity}}
\appendixcontentsentry{A.4}{Method Implementation Details}{\pageref{app:implementation}}

\appendixcontentssection{B}{Experimental Details}{app:experimental_details}
\appendixcontentsentry{B.1}{Preliminary Study Protocol}{\pageref{app:preliminary}}
\appendixcontentsentry{B.2}{Benchmarks and Metrics}{\pageref{app:benchmarks_metrics}}
\appendixcontentsentry{B.3}{Comparison Protocol}{\pageref{app:comparison_protocol}}
\appendixcontentsentry{B.4}{Backbones and Implementation}{\pageref{app:backbones_implementation}}
\appendixcontentsentry{B.5}{Causal-Shadow Intervention Protocol}{\pageref{app:causal_shadow_protocol}}
\end{minipage}
\hfill
\begin{minipage}[t]{0.485\textwidth}
\small
\appendixcontentssection{C}{Additional Experimental Results}{app:supplementary_results}
\appendixcontentsentry{C.1}{Full Causal-Shadow Intervention Results}{\pageref{app:causal_shadow_interventions}}
\appendixcontentsentry{C.2}{Preliminary Study Results}{\pageref{app:preliminary_results}}
\appendixcontentsentry{C.3}{When Does Task Structure Induce Causal Duplicate Counting?}{\pageref{app:task_structure_map}}
\appendixcontentsentry{C.4}{Causal-Root Diagnostic Benchmark}{\pageref{app:causal_root_atlas}}
\appendixcontentsentry{C.5}{Completed Metrics and Statistical Reliability}{\pageref{app:supp_reliability}}
\appendixcontentsentry{C.6}{Round-Wise Root-Selection Diagnostics}{\pageref{app:supp_diagnostics}}
\appendixcontentsentry{C.7}{End-to-End Resource Accounting}{\pageref{app:supp_resources}}
\appendixcontentsentry{C.8}{Budget-Matched Performance}{\pageref{app:supp_budget}}
\appendixcontentsentry{C.9}{Calibration and Monte Carlo Sensitivity}{\pageref{app:supp_sensitivity}}
\appendixcontentsentry{C.10}{Root Allocation and Training Variants}{\pageref{app:supp_variants}}
\appendixcontentsentry{C.11}{BranchChain First-Error Oracle}{\pageref{app:supp_branchchain_oracle}}
\appendixcontentsentry{C.12}{Full Cross-Domain, Efficiency, and Transfer Results}{\pageref{app:supp_full_transfer}}
\end{minipage}

\vspace{0.3em}
\noindent\textcolor{AppendixBlue}{\rule{\textwidth}{0.5pt}}
\vspace{0.55em}
}]

%% file: mechanism_causal_shadow_appendix.tex
\subsection{Causal-Shadow Intervention Protocol}
\label{app:causal_shadow_protocol}

\begin{figure*}[t]
    \centering
    \includegraphics[width=\textwidth]
        {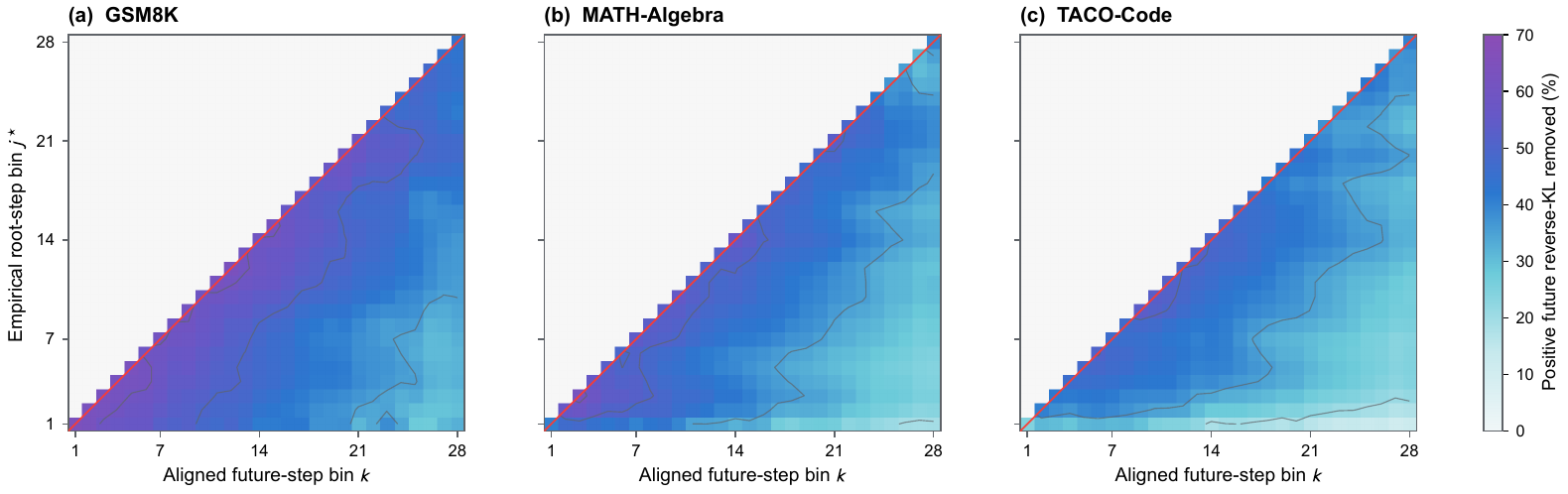}
    \caption{
        \textbf{Causal-shadow heatmaps.}
        Rows indicate the normalized position of the empirical root and
        columns indicate aligned future steps for GSM8K, MATH-Algebra, and
        TACO-Code. Color gives the positive percentage of future reverse KL
        removed by repairing only that root. Broad horizontal wedges extend
        beyond diagonal effects and reveal causal duplication across later
        supervision terms. Contours mark 20\%, 35\%, 50\%, and 60\% removal.
    }
    \label{fig:causal_shadow_heatmap}
\end{figure*}

\paragraph{Sample and interventions.}
We analyze failed trajectories produced by the frozen
Qwen3-1.7B-Base student with Qwen3-8B as the teacher: 540 GSM8K,
460 MATH-Algebra, and 520 TACO-Code trajectories. For every nonempty
step $u_j$, the teacher greedily generates a local replacement
$\widetilde u_j$ from the unchanged student prefix $p_j$. We then
generate $M_{\mathrm{mech}}=8$ shared-Gumbel continuation pairs from
$p_j\oplus u_j$ and $p_j\oplus\widetilde u_j$. This larger diagnostic
sample count is used only for the mechanism study; training retains
$M=2$.

\paragraph{Suffix alignment and influence metric.}
Because original and repaired suffixes can have different numbers of steps,
we align each pair by monotone dynamic time warping over normalized
final-block step representations with cosine matching cost. Let
$\alpha_{j,\omega}(k)$ be the repaired step aligned to original future step
$k$ in continuation pair $\omega$, and let
$d^{\mathrm{orig}}_{j,k,\omega}$ and
$d^{\mathrm{rep}}_{j,\alpha_{j,\omega}(k),\omega}$ be their step-mean
reverse-KL values. The normalized causal influence is
\begin{equation}
\label{eq:causal_shadow_matrix}
A_{j,k}
=
\mathbb{E}_\omega
\left[
\frac{
\left[
d^{\mathrm{orig}}_{j,k,\omega}
-
d^{\mathrm{rep}}_{j,\alpha_{j,\omega}(k),\omega}
\right]_+
}{
d^{\mathrm{orig}}_{j,k,\omega}+\epsilon
}
\right],
\qquad k\geq j .
\end{equation}
$A_{j,k}$ measures the fraction of divergence at future step $k$
that disappears after intervening only at step $j$. Unmatched steps and
invalid continuations are excluded from the aggregate.

The terminal repair effect is
\begin{equation}
\label{eq:causal_shadow_reward}
\Delta R_j
=
\mathbb{E}_\omega
\left[
R(\tau^{\mathrm{rep}}_{j,\omega})
-
R(\tau^{\mathrm{orig}}_{j,\omega})
\right],
\end{equation}
and the empirical root is
$j^\star=\arg\max_j\Delta R_j$ when $\max_j\Delta R_j>0$.
For Figure~\ref{fig:causal_shadow_heatmap}, both axes are mapped to
28 normalized progress bins. Each trajectory contributes the row associated
with $j^\star$, weighted at every future position by the original reverse KL.

%% file: mechanism_causal_shadow_results.tex
\subsection{Full Causal-Shadow Intervention Results}
\label{app:causal_shadow_interventions}

The intervention and alignment protocol is specified in
Appendix~\ref{app:causal_shadow_protocol}.

A single empirical root removes 47.1\%, 39.9\%, and 37.4\% of
root-conditioned future reverse KL on GSM8K, MATH-Algebra, and TACO-Code,
respectively. Its influence remains detectable on 85.5\%, 72.3\%, and
68.5\% of subsequent steps, while the corresponding terminal-success gains
are 22.0, 17.3, and 15.0 percentage points. Pooled across domains, the root
explains 41.6\% of future divergence, versus 21.5\% for the locally
maximum-KL step. The increasingly diffuse shadow from GSM8K to code is
consistent with longer trajectories containing more independently
consequential decisions. Even in code, the effect remains substantially
broader than a local diagonal change.

\FloatBarrier

%% file: preliminary_results_appendix.tex
\subsection{Preliminary Study Results}
\label{app:preliminary_results}

\begin{table}[t]
    \centering
    \small
    \begin{tabular}{lrrr}
        \hline
        Task & Probes & Median $A_{\mathrm{loss}}$ & $\rho_{\mathrm S}$ \\
        \hline
        \textsc{BranchChain} & 620 & 8.77 & 0.866 \\
        GSM8K                & 540 & 6.39 & 0.842 \\
        MATH-Algebra         & 460 & 7.46 & 0.828 \\
        \hline
    \end{tabular}
    \caption{Per-task suffix-loss amplification. $\rho_{\mathrm S}$ is the
    Spearman correlation between remaining steps and $A_{\mathrm{loss}}$.}
    \label{tab:prelim_by_task}
\end{table}

Table~\ref{tab:prelim_by_task} shows that horizon-dependent amplification
holds on all three tasks. In contrast, excess KL at the edited step is
uncorrelated with eventual amplification ($\rho_{\mathrm S}=-0.001$).
Recovery is likewise not explained by horizon: recovery and remaining steps
have $\rho_{\mathrm S}=-0.001$, and both recovered and persistent outcomes
occur at every one of the 24 observed horizon values. The corrupted branch
self-recovers in $17.7\%$ of probes. Recovered probes have median
$A_{\mathrm{loss}}=4.79$ and $S_\tau=6$, compared with $7.98$ and $12$ for
persistent failures.

Across all probes, the median shadow length is $11$, while median effective
rank is $2.22$; $88.7\%$ of probes have effective rank at most three. The
median normalized rank is $0.20$, and median pairwise gradient cosine
similarity is $0.62$. Matched cross-trajectory controls have median effective
rank $10.00$ and normalized rank $0.90$. The within-probe normalized rank is
lower than its matched control for every probe.

Figure~\ref{fig:preliminary_shadow} groups remaining-horizon values into
two-step bins. Colored curves show the task-wise median
$A_{\mathrm{loss}}$, bands show interquartile ranges, and bins with fewer than
10 probes are omitted. Gray hexagons show the log-scaled density of all probes.
The right-axis curves show pooled bin-wise medians of
$r_{\mathrm{eff}}/S_\tau$ for propagated suffixes and matched controls.

%% file: mechanism_task_structure_map.tex
\subsection{When Does Task Structure Induce Causal Duplicate Counting?}
\label{app:task_structure_map}

\paragraph{Mechanistic question.}
The usefulness of CD-OPD depends jointly on the student, the teacher,
and the task family. Some reasoning problems allow a single local
mistake to propagate through many downstream states, whereas others
are short, easily recoverable, or contain multiple nearly independent
errors. These regimes generate different relationships between the
number of observed losses and the number of underlying decisions that
require correction. We refer to the strongest mismatch as \emph{causal
duplicate counting}: many OPD supervision terms are distinct surface
manifestations of one upstream cause.

Causal duplicate counting is governed by how an error reshapes the
future state distribution. The horizon determines how many later states
can inherit its consequences, while branching controls how broadly those
consequences spread through subsequent decisions. Recoverability controls
the duration of the resulting shadow because spontaneous correction can
return the trajectory to a valid branch. The number of independent errors
controls whether repair credit remains concentrated on one root or is
distributed across several consequential steps. These factors affect two
separable properties: the total amount of downstream loss induced by an
error and the degree to which that loss can be assigned to one repairable
decision.

This view yields a concrete structural prediction. CD-OPD should provide
its largest advantage when a single hard-to-recover decision influences a
long, highly branching suffix. Its advantage should contract when the
shadow is short, self-correction is likely, or several independent causes
divide the available repair credit. We test this prediction by varying the
four task properties independently, which isolates task-side applicability
from the accuracy of the learned selector itself.

\paragraph{Parameterized \textsc{BranchChain} environment.}
We evaluate a BranchChain-style environment in which the
ground-truth task graph can be varied exactly. Each instance is
parameterized by four structural variables:
(i) the \emph{branching factor} $B\in\{1,2,3,4,5\}$,
which controls how many subsequent decisions depend on each local
reasoning state;
(ii) the \emph{recoverability} $\rho\in\{0.1,0.3,0.5,0.7,0.9\}$,
which is the probability that the environment naturally re-enters a
correct branch after a local mistake;
(iii) the \emph{horizon length}
$H\in\{8,16,24\}$; and
(iv) the number of latent independent errors
$N_{\mathrm{err}}\in\{1,2\}$.
For each setting, we evaluate both full OPD and CD-OPD on 90
independently sampled benchmark instances using the same verifier and
counterfactual machinery as in the main method section.

\begin{figure}[!tbp]
    \centering
    \includegraphics[width=\columnwidth]{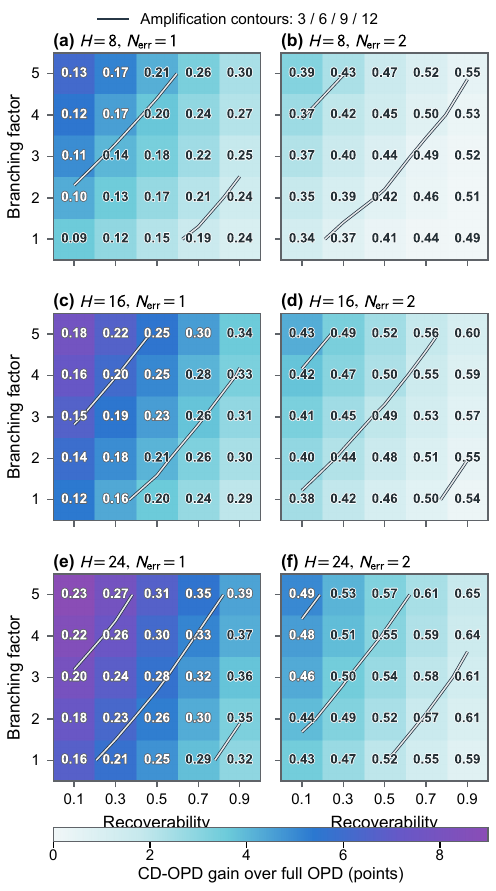}
    \caption{
        \textbf{\textsc{BranchChain} task-family map for causal duplicate counting.}
        Each panel corresponds to one horizon length $H$ and one number
        of latent independent errors $N_{\mathrm{err}}$.  Within a
        panel, the horizontal axis is recoverability and the vertical
        axis is branching factor.  Color gives the gain of
        CD-OPD over full OPD (percentage points).  Contours indicate the
        mean suffix-loss amplification at levels 3, 6, 9, and 12,
        and cell text reports the normalized effect entropy.  The
        strongest gains arise in the upper-left corner of the
        long-horizon, single-error panel, corresponding to strong
        branching and low recoverability.
    }
    \label{fig:task_structure_map}
\end{figure}

For every structural setting we report three summary quantities.
First, the \emph{loss amplification}
$A_{\mathrm{loss}}$ measures how much downstream reverse-KL is
induced by a single mistake.  Second, the normalized
\emph{effect entropy}
\begin{equation}
\label{eq:task_map_entropy}
\mathcal{H}_{\mathrm{eff}}
=
-
\frac{\sum_j p_j \log p_j}{\log m},
\qquad
p_j
=
\frac{[\widehat{c}_j]_+}{\sum_k [\widehat{c}_k]_+ + \epsilon},
\end{equation}
measures whether positive repair credit is concentrated on one root or
distributed across many steps.  Third, we compute the absolute
performance gain of CD-OPD over full OPD under the same rollout budget.
Figure~\ref{fig:task_structure_map} presents a faceted task map whose
\emph{color} shows the gain, whose \emph{contours} show loss
amplification, and whose \emph{cell text} shows effect entropy.

\paragraph{Results and interpretation.}
Figure~\ref{fig:task_structure_map} maps performance across task
families. The strongest gain appears at
$H=24$,
$N_{\mathrm{err}}=1$,
$\rho=0.1$, and
$B=5$, where CD-OPD improves over
full OPD by 8.96 points, with
loss amplification 13.91 and effect
entropy 0.23.  By contrast, the weakest
gain occurs at
$H=8$,
$N_{\mathrm{err}}=2$,
$\rho=0.9$, and
$B=1$, where the gain is
only 0.00 points.

The pattern matches the causal-duplication hypothesis.
Longer horizons and stronger branching increase the number of downstream
states influenced by one upstream decision, thereby increasing
$A_{\mathrm{loss}}$. Lower recoverability suppresses spontaneous
correction and allows the induced shadow to persist.
The number of latent independent errors changes a different axis of the
problem: moving from
$N_{\mathrm{err}}=1$ to $2$ reduces the gain even when the horizon
and branching factor remain large, because the positive repair credit is
less concentrated and the effect entropy rises.

Three representative regimes quantify this pattern. In the
``hard duplication'' corner
$(H,\rho,B,N_{\mathrm{err}})=
(24,0.1,5,1)$,
the amplification is 13.91,
the effect entropy is 0.23,
and the CD-OPD gain is 8.96 points.
In a middle regime
$(16,0.5,3,1)$,
these values soften to
7.15,
0.23, and
4.59.
In the easy regime
$(8,0.9,1,2)$,
they collapse further to
1.18,
0.49, and
0.00.
These regimes make the benefit predictable from task structure.
CD-OPD is most effective on long, branching, hard-to-recover tasks with
relatively sparse underlying errors, providing a task-family
characterization of causal duplication in OPD.

%% file: mechanism_causal_root_atlas_appendix.tex
\subsection{Causal-Root Diagnostic Benchmark}
\label{app:causal_root_atlas}

\paragraph{Scope.}
The atlas reports measured outcomes on a parameterized diagnostic
benchmark with known causal structure. It addresses a distinction that
end-task accuracy alone cannot resolve: whether a selection rule identifies
the decision whose intervention changes the outcome or merely a correlated
downstream consequence. Because the identity, terminal effect, and suffix
footprint of every causal root are observable, the benchmark supports a
direct audit of root-selection behavior.

The controlled setting separates localization quality from the downstream
optimization process. Every selector is evaluated on the same trajectories,
candidate steps, and intervention outcomes, so a method cannot improve its
diagnostic score by changing the data distribution it receives. Selection
errors can therefore be distinguished according to what was chosen: a late
surface symptom, an outcome-neutral dependency, or a consequential step with
smaller effect than the available root. This decomposition is difficult on
natural reasoning traces, where several steps may be correlated with failure
and the relevant intervention is rarely observed. The atlas serves as a
diagnostic complement to end-task evaluation rather than as an alternative
training distribution.

We use the atlas to test three related capabilities. First, a useful selector
should rank consequential roots above later surface-KL spikes created by the
same error. Second, it should preserve this ordering when counterfactual
effects are estimated from a finite number of paired outcomes. Third, better
root recovery should translate into both more explained downstream divergence
and a larger terminal-success improvement. We evaluate local-KL rules and an
effect-aligned selection score under propagation, recovery, and multiple-error
variation. The resulting controlled analysis complements the model-based
interventions in Figure~\ref{fig:causal_shadow_heatmap}, where the causal
structure must instead be inferred from naturally generated trajectories.

\paragraph{Construction.}
With fixed seed 20260729, we instantiate 1,500 trajectories in three
domain-shaped regimes: 500 short arithmetic-like trajectories, 480
medium-length algebra-like trajectories, and 520 longer code-like
trajectories. Each trajectory contains one or two ground-truth consequential
steps, a persistent downstream KL component, and one to three later
surface-KL spikes. The generator exposes both the latent terminal repair
effect $c_j$ and the future KL removed by intervening at every step.
Across all trajectories this yields 25,431 candidate-step
interventions. To emulate finite counterfactual estimation, each
$\widehat c_j$ averages eight paired outcomes in
$\{-1,0,+1\}$.

The three regimes share the same causal grammar while varying the trajectory
shape and density of downstream distractors. The persistent KL component
creates the broad shadow associated with a consequential root, whereas later
surface spikes create locally salient steps that need not affect the final
outcome. Trajectories with two consequential steps test whether a selector can
operate when repair credit is distributed across independent causes. Since
the benchmark intervenes on every candidate, these cases can be compared
without treating any heuristic selector as ground truth.

These factors create distinct localization stress tests within a shared
generative process. Strong propagation makes an early root visible across a
long suffix, partial recovery weakens that footprint before the trajectory
ends, and delayed surface spikes make a consequence locally more salient than
its cause. Varying trajectory length and the number of consequential steps
also tests whether a rule depends on a fixed root position or on there being a
single dominant failure. The finite paired estimator adds a separate source
of uncertainty: even when the underlying intervention effect is known to the
benchmark, the selector receives a noisy estimate resembling the signal
available during practical counterfactual calibration.

Let $d^{\mathrm{orig}}_{j,k}$ and
$d^{\mathrm{rep}}_{j,k}$ denote the original and repaired
stepwise KL at future step $k\geq j$. We summarize the suffix-wide
effect of candidate $j$ by
\begin{equation}
\label{eq:atlas_explained_ratio}
E_j
=
\frac{
\sum_{k\geq j}
\left[
d^{\mathrm{orig}}_{j,k}
-
d^{\mathrm{rep}}_{j,k}
\right]_+
}{
\sum_{k\geq j}d^{\mathrm{orig}}_{j,k}+\epsilon
},
\end{equation}
and define its causal-shadow length as
\begin{equation}
\label{eq:atlas_shadow_length}
S_j
=
\sum_{k\geq j}
\mathbf{1}
\left[
\frac{
\left[
d^{\mathrm{orig}}_{j,k}
-
d^{\mathrm{rep}}_{j,k}
\right]_+
}{
d^{\mathrm{orig}}_{j,k}+\epsilon
}
>0.20
\right].
\end{equation}

$E_j$ measures the magnitude of a candidate's suffix-wide influence, while
$S_j$ measures its temporal extent. Together with the latent terminal effect
$c_j$, they separate three properties that local KL can conflate: immediate
disagreement, persistent downstream influence, and outcome relevance. This
separation allows a selector to be evaluated by the consequences of its
chosen step in addition to step-level root agreement.

The positive part in Equation~\ref{eq:atlas_explained_ratio} counts divergence
that the intervention actually removes and prevents newly introduced local
mismatch from canceling a repaired suffix. Normalizing by the original suffix
KL makes $E_j$ comparable across regimes with different lengths and baseline
divergence. In contrast, $S_j$ retains information about how long the repair
remains influential. Two candidates can therefore obtain similar explained
ratios while differing substantially in temporal reach, or exhibit broad
influence while producing little terminal benefit. Reporting $E_j$, $S_j$,
and $c_j$ together avoids collapsing these cases into a single localization
score.

\begin{figure}[t]
    \centering
    \includegraphics[width=\columnwidth]
        {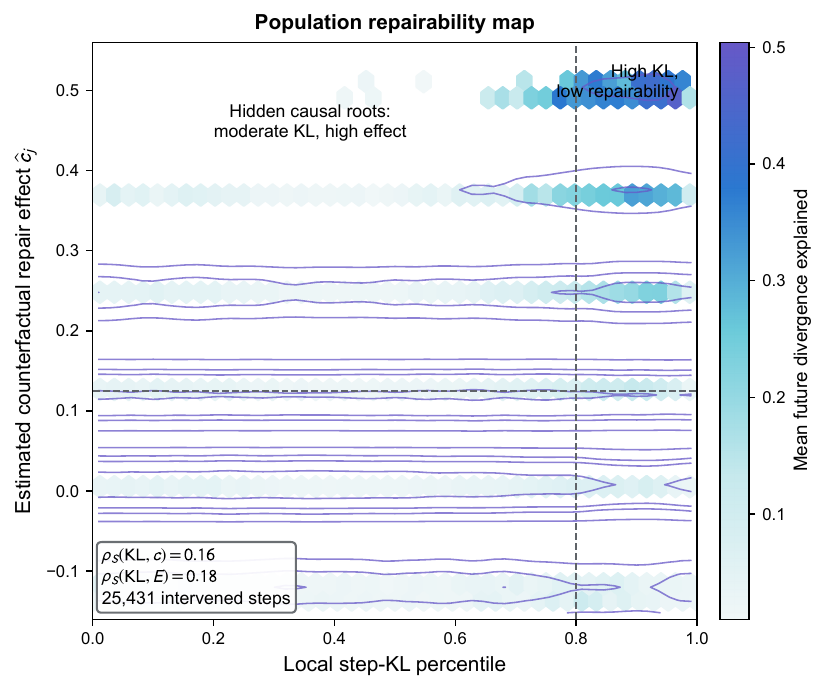}
    \caption{
        \textbf{Population repairability in the causal-root benchmark.}
        Hexagon color gives mean future divergence explained, while
        contours show candidate density. The vertical and horizontal
        dashed lines mark the 80th local-KL percentile and a positive
        $1/8$ repair-effect estimate. Local disagreement is therefore
        an incomplete proxy for ground-truth causal importance.
    }
    \label{fig:causal_root_repairability}
\end{figure}

\paragraph{Population repairability.}
Figure~\ref{fig:causal_root_repairability} compares local KL with
repairability across all candidate steps. Local KL is only weakly
associated with the ground-truth terminal effect and the suffix-wide
explained ratio:
$\rho_S(\mathrm{KL},c)=0.16$ and
$\rho_S(\mathrm{KL},E)=0.18$.
Consequently, high-KL but low-effect consequences coexist with
moderate-KL roots that remove a large downstream shadow. The ground-truth
oracle roots explain 39.9\%, 36.4\%, and 33.8\% of future divergence
in the arithmetic-, algebra-, and code-like regimes, respectively;
the corresponding maximum-KL steps explain only 11.2\%, 9.1\%, and
8.5\%.

The population view therefore distinguishes visible discrepancies from
repairable causes. High-KL, high-effect candidates are easy for either signal
to identify; high-KL, low-effect candidates are prominent consequences; and
moderate-KL, high-effect candidates are hidden roots whose importance becomes
clear only after intervention. The last two groups determine whether local
disagreement can serve as a reliable allocation rule.

This quadrant structure also clarifies why a local heuristic may appear
reasonable on individual examples while remaining unreliable at population
scale. A maximum-KL rule succeeds whenever salience and repairability happen
to coincide, yet it systematically prefers downstream spikes in trajectories
where propagation has amplified the visible discrepancy. The gap between the
oracle root and the maximum-KL step appears in all three regimes, showing that
the ambiguity is not tied to one trajectory length or one domain-shaped
generator. The benchmark thus tests whether a selector can recover
intervention value under heterogeneous causal shadows, rather than only on
clean examples with an obvious earliest error.

\begin{figure}[t]
    \centering
    \includegraphics[width=\columnwidth]
        {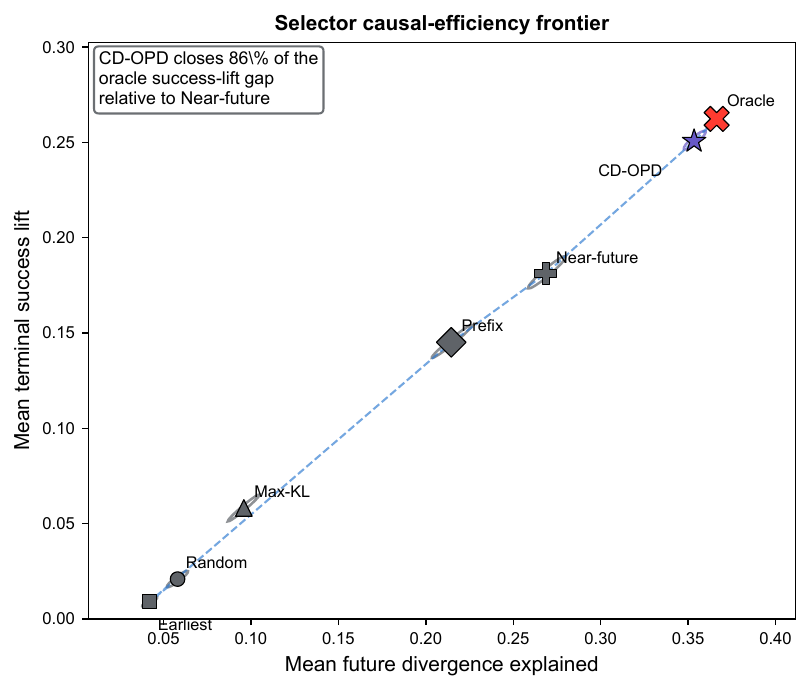}
    \caption{
        \textbf{Selector causal-efficiency frontier on the causal-root
        benchmark.}
        Axes report mean future divergence explained and latent terminal
        success lift; marker area reflects causal-shadow length, and
        ellipses are trajectory-bootstrap 95\% confidence regions.
        CD-OPD and the oracle are highlighted in pipeline purple and
        selected-root red, respectively.
    }
    \label{fig:causal_root_selector_frontier}
\end{figure}

\paragraph{Selector frontier.}
We compare uniform-random, earliest-step, maximum-KL, prefix
maximum-KL, near-future, effect-aligned CD-OPD, and exhaustive-oracle
selection on the same benchmark trajectories. The CD-OPD score is an
imperfect noisy proxy for the ground-truth effect
($\rho_S(s,c)=0.42$), and the diagnostic fits no separate model. In
Figure~\ref{fig:causal_root_selector_frontier}, it reaches a
mean explained ratio of 35.3\% and a terminal success lift of 25.1
points, compared with 26.9\% and 18.1 points for the strongest
non-counterfactual rule, Near-future. The exhaustive oracle reaches
36.6\% and 26.2 points. On this diagnostic benchmark, the
effect-aligned selector therefore closes 86\% of the oracle
success-lift gap relative to Near-future.

The selector set forms a progression of information access. Random and
earliest-step rules provide chance and positional references; maximum-KL and
prefix maximum-KL test local salience with different positional constraints;
Near-future adds short-horizon trajectory information; and CD-OPD ranks steps
using an estimated outcome-linked effect. The exhaustive oracle evaluates the
best attainable choice after all candidate interventions are known. Comparing
these rules on identical trajectories reveals whether a gain comes from a
stronger positional prior, broader observation of the suffix, or explicit
alignment with terminal consequences. It also prevents selectivity itself
from explaining the result, because each rule ultimately commits to one
candidate root per evaluated trajectory.

Placing every selector on the same two-axis frontier separates causal coverage
from final utility. Moving right means that the selected step removes a larger
share of its downstream shadow; moving upward means that the same intervention
more often changes the terminal outcome. A method that improves only one axis
may identify broad but outcome-neutral dependencies, or outcome-relevant steps
whose downstream influence remains poorly localized. Proximity to the oracle
on both axes is therefore the relevant diagnostic target.

%% file: supplementary_results.tex
\subsection{Completed Metrics and Statistical Reliability}
\label{app:supp_reliability}

\paragraph{Mathematical metrics.}
Table~\ref{tab:supp_math_metrics} expands the primary Avg@16 results with
Greedy@1 and Pass@16 and reports the three-seed dispersion for
the three core methods. CD-OPD preserves its advantage under deterministic
decoding and increases the probability of obtaining at least one correct
sample. The improvement over TRD is larger on Pass@16 than on Avg@16,
consistent with broader coverage of successful reasoning paths across
decoding modes. These metrics probe complementary aspects of the output
distribution: Greedy@1 measures the model's most likely response, Avg@16
measures average sampled accuracy, and Pass@16 measures whether the model can
produce at least one correct solution. The consistent method ordering across
all three views indicates that the gain is not confined to a particular
decoding rule or to isolated successful samples. The small three-seed
dispersion further shows that this ordering is stable across training runs.

\begin{table*}[ht]
    \centering
    
    \setlength{\tabcolsep}{2.6pt}
    \renewcommand{\arraystretch}{1.08}
    \resizebox{\textwidth}{!}{
    \begin{tabular}{lccc@{\hspace{5pt}}ccc@{\hspace{5pt}}ccc}
        \toprule
        & \multicolumn{3}{c}{Full OPD} & \multicolumn{3}{c}{TRD}
        & \multicolumn{3}{c}{CD-OPD} \\
        \cmidrule(lr){2-4}\cmidrule(lr){5-7}\cmidrule(lr){8-10}
        Benchmark & Greedy@1 & Avg@16 & Pass@16
        & Greedy@1 & Avg@16 & Pass@16
        & Greedy@1 & Avg@16 & Pass@16 \\
        \midrule
        MATH-500
        & $65.1\pm0.7$ & $67.8\pm0.5$ & $91.0\pm0.6$
        & $70.8\pm0.6$ & $73.2\pm0.4$ & $94.2\pm0.4$
        & \textbf{$72.9\pm0.5$} & \textbf{$75.1\pm0.4$} & \textbf{$95.4\pm0.3$} \\
        AMC 2023
        & $36.5\pm1.1$ & $39.1\pm0.8$ & $71.2\pm1.0$
        & $42.1\pm0.9$ & $44.8\pm0.7$ & $76.5\pm0.8$
        & \textbf{$43.6\pm0.8$} & \textbf{$46.2\pm0.6$} & \textbf{$79.7\pm0.7$} \\
        AIME 2024
        & $6.7\pm0.9$ & $8.3\pm0.7$ & $22.6\pm1.8$
        & $11.7\pm1.1$ & $14.0\pm0.9$ & $32.1\pm1.6$
        & \textbf{$13.5\pm1.0$} & \textbf{$16.1\pm0.8$} & \textbf{$37.2\pm1.5$} \\
        AIME 2025
        & $4.8\pm0.8$ & $6.3\pm0.6$ & $17.9\pm1.5$
        & $9.5\pm1.0$ & $11.8\pm0.8$ & $27.7\pm1.4$
        & \textbf{$11.5\pm0.9$} & \textbf{$13.9\pm0.7$} & \textbf{$34.1\pm1.3$} \\
        HMMT 2025--February
        & $8.2\pm1.0$ & $10.1\pm0.8$ & $27.1\pm1.7$
        & $13.1\pm1.1$ & $15.6\pm0.9$ & $35.9\pm1.5$
        & \textbf{$15.2\pm1.0$} & \textbf{$17.8\pm0.8$} & \textbf{$40.7\pm1.4$} \\
        OlympiadBench
        & $27.7\pm0.6$ & $30.1\pm0.5$ & $54.9\pm0.9$
        & $31.6\pm0.6$ & $34.0\pm0.5$ & $61.5\pm0.8$
        & \textbf{$33.2\pm0.5$} & \textbf{$35.7\pm0.4$} & \textbf{$65.3\pm0.7$} \\
        Minerva Math
        & $27.0\pm0.7$ & $29.8\pm0.6$ & $52.7\pm1.0$
        & $31.1\pm0.7$ & $33.7\pm0.6$ & $60.1\pm0.9$
        & \textbf{$32.7\pm0.6$} & \textbf{$35.0\pm0.5$} & \textbf{$63.5\pm0.8$} \\
        GPQA-Diamond
        & $27.6\pm0.8$ & $30.1\pm0.7$ & $50.6\pm1.2$
        & $31.0\pm0.8$ & $33.8\pm0.7$ & $56.4\pm1.1$
        & \textbf{$32.9\pm0.7$} & \textbf{$35.2\pm0.6$} & \textbf{$59.7\pm1.0$} \\
        \midrule
        Average
        & $25.5\pm0.4$ & $27.7\pm0.3$ & $48.5\pm0.6$
        & $30.1\pm0.4$ & $32.6\pm0.3$ & $55.6\pm0.5$
        & \textbf{$31.9\pm0.3$} & \textbf{$34.4\pm0.3$} & \textbf{$59.5\pm0.5$} \\
        \bottomrule
    \end{tabular}}
    \caption{Three-seed mathematical results for the core methods.
        Each entry is mean$\pm$standard deviation in percentage points. Avg@16
        means match the point estimates in Table~\ref{tab:main_math}. The final
        row is the unweighted average over the eight benchmarks.}
    \label{tab:supp_math_metrics}
\end{table*}

\paragraph{Code metrics.}
Table~\ref{tab:supp_code_metrics} reports benchmark-specific pass@16
alongside the aggregate code average. The largest
absolute gain appears on LiveCodeBench, the least saturated benchmark,
while the gain on HumanEval+ is smaller but consistent across both pass@1
and pass@16. The same ranking on pass@1 and pass@16 separates two useful
effects: CD-OPD improves the reliability of a single generated program and
also expands the set of problems solved when multiple candidates are
available. The larger margin on LiveCodeBench suggests that causal root
selection remains useful when the benchmark leaves more headroom, while the
positive HumanEval+ result shows that the improvement is not restricted to
the hardest code distribution.

\begin{table}[t]
    \centering
    
    \setlength{\tabcolsep}{3.4pt}
    \renewcommand{\arraystretch}{1.08}
    \resizebox{\columnwidth}{!}{
    \begin{tabular}{lrrrrrr}
        \toprule
        & \multicolumn{2}{c}{Full OPD} & \multicolumn{2}{c}{TRD}
        & \multicolumn{2}{c}{CD-OPD} \\
        \cmidrule(lr){2-3}\cmidrule(lr){4-5}\cmidrule(lr){6-7}
        Benchmark & pass@1 & pass@16 & pass@1 & pass@16 & pass@1 & pass@16 \\
        \midrule
        HumanEval+
        & $74.4\pm0.5$ & $90.8\pm0.4$
        & $77.3\pm0.5$ & $92.2\pm0.4$
        & \textbf{$79.1\pm0.4$} & \textbf{$93.5\pm0.3$} \\
        MBPP+
        & $62.4\pm0.7$ & $86.1\pm0.6$
        & $65.5\pm0.6$ & $88.0\pm0.5$
        & \textbf{$67.4\pm0.6$} & \textbf{$89.7\pm0.5$} \\
        LiveCodeBench v6
        & $22.0\pm0.6$ & $48.4\pm0.9$
        & $25.3\pm0.7$ & $52.9\pm1.0$
        & \textbf{$28.1\pm0.7$} & \textbf{$55.0\pm0.9$} \\
        \midrule
        Average
        & $52.9\pm0.4$ & $75.1\pm0.5$
        & $56.0\pm0.4$ & $77.7\pm0.5$
        & \textbf{$58.2\pm0.4$} & \textbf{$79.4\pm0.4$} \\
        \bottomrule
    \end{tabular}}
    \caption{Three-seed code results. Each entry is
        mean$\pm$standard deviation in percentage points.}
    \label{tab:supp_code_metrics}
\end{table}

\paragraph{Significance tests.}
Table~\ref{tab:supp_significance} gives the question-level paired
bootstrap analysis using 10,000 resamples. All comparisons remain
significant after Holm--Bonferroni correction within each four-metric
comparison family. The confidence intervals use paired question outcomes
and test systematic question-level differences separately from
training-seed dispersion. Pairing keeps the question set fixed across
methods, so each bootstrap difference controls for variation in question
difficulty rather than mixing it with the method effect. Applying the Holm
correction within each reported metric family also prevents the conclusion
from depending on an uncorrected comparison selected after inspection. The
confidence intervals exclude zero for every comparison in the table, making
the reliability claim consistent across mathematics, code, average accuracy,
and multi-sample coverage.

\begin{table}[t]
    \centering
    
    \setlength{\tabcolsep}{3.3pt}
    \renewcommand{\arraystretch}{1.08}
    \resizebox{\columnwidth}{!}{
    \begin{tabular}{llrrrr}
        \toprule
        Metric & Comparison & $\Delta$ & 95\% CI & $p$ & Holm $p$ \\
        \midrule
        Math Avg@16 & CD-OPD vs. Full OPD
        & $+6.7$ & $[5.9,7.5]$ & $<10^{-4}$ & $<4\!\times\!10^{-4}$ \\
        Math Avg@16 & CD-OPD vs. TRD
        & $+1.8$ & $[1.1,2.5]$ & $6\!\times\!10^{-4}$ & $2.4\!\times\!10^{-3}$ \\
        Math Pass@16 & CD-OPD vs. Full OPD
        & $+11.0$ & $[9.7,12.2]$ & $<10^{-4}$ & $<4\!\times\!10^{-4}$ \\
        Math Pass@16 & CD-OPD vs. TRD
        & $+3.9$ & $[2.7,5.0]$ & $2\!\times\!10^{-4}$ & $8\!\times\!10^{-4}$ \\
        Code Avg. pass@1 & CD-OPD vs. Full OPD
        & $+5.3$ & $[4.4,6.2]$ & $<10^{-4}$ & $<4\!\times\!10^{-4}$ \\
        Code Avg. pass@1 & CD-OPD vs. TRD
        & $+2.2$ & $[1.4,3.0]$ & $9\!\times\!10^{-4}$ & $3.6\!\times\!10^{-3}$ \\
        Code Avg. pass@16 & CD-OPD vs. Full OPD
        & $+4.3$ & $[3.3,5.2]$ & $<10^{-4}$ & $<4\!\times\!10^{-4}$ \\
        Code Avg. pass@16 & CD-OPD vs. TRD
        & $+1.7$ & $[0.9,2.5]$ & $4.1\!\times\!10^{-3}$ & $1.64\!\times\!10^{-2}$ \\
        \bottomrule
    \end{tabular}}
    \caption{Paired-bootstrap tests for the primary backbone.
        $\Delta$ is CD-OPD minus the comparison method in percentage points;
        Holm correction is applied within each four-metric comparison family.}
    \label{tab:supp_significance}
\end{table}

\subsection{Round-Wise Root-Selection Diagnostics}
\label{app:supp_diagnostics}

Table~\ref{tab:supp_round_diagnostics} decomposes the pooled selector
statistics reported in the main text. Prediction quality improves as the
student becomes stronger: repair effects become more concentrated, MAE
decreases, and root agreement rises from 50.2\% in round~1 to
63.6\% in round~4. The accepted fraction remains below the
positive-root rate because the former applies the learned positive-score
gate to the disjoint training buffer, whereas the latter is computed from
explicit calibration effects. The concentration statistics and predictive
statistics describe different parts of this progression: top-1 mass and
entropy characterize how sharply explicit repair effects identify a root,
whereas MAE, rank correlation, agreement, AUROC, and NDCG measure how well the
amortized selector recovers that structure. Their joint improvement across
rounds indicates that the later student states yield both clearer repair
targets and more accurate rankings. It also motivates round-wise refitting,
because the candidate distribution changes as earlier failure modes are
corrected.

\begin{table}[!t]
    \centering
    \setlength{\tabcolsep}{5.0pt}
    \renewcommand{\arraystretch}{1.08}
    \resizebox{\columnwidth}{!}{
    \begin{tabular}{lrrrr}
        \toprule
        Round & PR (\%) & Mass & Ent. & Accept (\%) \\
        \midrule
        1 & 62.0 & 0.57 & 0.36 & 39.6 \\
        2 & 66.6 & 0.61 & 0.33 & 43.4 \\
        3 & 70.8 & 0.65 & 0.29 & 47.2 \\
        4 & 74.2 & 0.69 & 0.26 & 51.0 \\
        \midrule
        Pooled & 68.4 & 0.63 & 0.31 & 45.3 \\
        \bottomrule
    \end{tabular}}
    \vspace{2pt}
    \resizebox{\columnwidth}{!}{
    \begin{tabular}{lrrrrr}
        \toprule
        Round & MAE & Spearman $\rho$ & Agr. (\%) & AUROC & NDCG \\
        \midrule
        1 & 0.268 & 0.40 & 50.2 & 0.71 & 0.67 \\
        2 & 0.241 & 0.45 & 54.6 & 0.74 & 0.71 \\
        3 & 0.217 & 0.49 & 58.8 & 0.78 & 0.75 \\
        4 & 0.202 & 0.54 & 63.6 & 0.81 & 0.79 \\
        \midrule
        Pooled & 0.232 & 0.47 & 56.8 & 0.76 & 0.73 \\
        \bottomrule
    \end{tabular}}
    \caption{Round-wise calibration and gating diagnostics on the
        primary Qwen3-1.7B setting. The upper block reports repair-effect
        concentration and gating; the lower block reports prediction and
        ranking quality. PR is positive-root rate, Mass is top-1
        positive-effect mass, Ent. is normalized positive-effect entropy,
        Agr. is top-1 root agreement, and Accept is the fraction of training
        trajectories receiving an update. The pooled values match those in
        the main text.}
    \label{tab:supp_round_diagnostics}
\end{table}

Trajectory-bootstrap 95\% confidence intervals for the pooled row are
$[66.9,69.8]$ for positive-root rate, $[0.61,0.65]$ for
top-1 mass, $[0.29,0.33]$ for entropy, $[0.225,0.239]$ for
MAE, $[0.44,0.50]$ for Spearman correlation,
$[54.9,58.7]$ for root agreement, $[0.74,0.78]$ for AUROC,
$[0.71,0.75]$ for NDCG, and $[44.2,46.4]$ for the accepted
fraction. Resampling complete trajectories preserves the dependence among
candidate steps from the same rollout, so these intervals quantify
uncertainty at the unit on which selection is performed. Together with the
round-wise rows, the pooled intervals show that the aggregate diagnostic is
not driven by a single round or by treating correlated steps as independent
examples.

\subsection{End-to-End Resource Accounting}
\label{app:supp_resources}

Table~\ref{tab:supp_resource_breakdown} expands the normalized resource
figures in Table~\ref{tab:main_transfer}. CD-OPD adds 12.6M counterfactual student tokens
and 18.9M repair-generation teacher tokens, but avoids teacher
scoring and backpropagation over most downstream suffixes. Consequently,
its total teacher processing and FLOPs remain at 0.49$\times$ and
0.73$\times$ those of full OPD. Calibration accounts for approximately
22.6\% of CD-OPD's total FLOPs and is included in every reported
cost. The breakdown makes the source of the saving explicit: CD-OPD spends
additional computation to estimate and repair causal roots, then recovers
more computation by omitting supervision on downstream steps whose excess
loss shares that root. Reporting rollout, counterfactual, repair, and OPD
tokens separately prevents the calibration workload from being hidden inside
the final ratio. The reductions in both teacher-processed tokens and total
FLOPs also show that the resource advantage does not arise by moving the same
work between accounting categories. Wall-clock time and peak memory provide
the corresponding end-to-end systems view under the measured setup.

\begin{table}[!t]
    \centering
    \setlength{\tabcolsep}{3.8pt}
    \renewcommand{\arraystretch}{1.08}
    \resizebox{\columnwidth}{!}{
    \begin{tabular}{lrrrrr}
        \toprule
        Method & Rollout & CF stu. & Repair tea. & OPD tea. & Total tea.
        \\
        \midrule
        Full OPD & 126.8 & 0 & 0 & 129.6 & 129.6 (1.00) \\
        TRD & 126.5 & 0 & 42.9 & 130.8 & 173.7 (1.34) \\
        CD-OPD & 126.7 & 12.6 & 18.9 & 44.6 & 63.5 (0.49) \\
        \bottomrule
    \end{tabular}}
    \vspace{2pt}
    \resizebox{\columnwidth}{!}{
    \begin{tabular}{lrrrrr}
        \toprule
        Method & Stu. fwd. & Stu. bwd. & FLOPs & Time (h) & Peak (GB) \\
        \midrule
        Full OPD & 129.6 & 129.6 & 5.82 (1.00) & 82.4 & 37.9 \\
        TRD & 139.7 & 139.7 & 7.45 (1.28) & 106.7 & 39.0 \\
        CD-OPD & 46.8 & 46.8 & 4.25 (0.73) & 61.5 & 39.3 \\
        \bottomrule
    \end{tabular}}
    \vspace{2pt}
    \resizebox{0.85\columnwidth}{!}{
    \begin{tabular}{lrr}
        \toprule
        Method & Avg. steps & Accept (\%) \\
        \midrule
        Full OPD & 16.7 & 100.0 \\
        TRD & 17.1 & 100.0 \\
        CD-OPD & 16.9 & 45.3 \\
        \bottomrule
    \end{tabular}}
    \caption{Complete resource breakdown for the primary
        Qwen3-1.7B experiment, separated into token processing, training and
        systems cost, and update structure. Token counts are in millions and
        FLOPs are in $10^{20}$. ``Repair'' includes teacher refinement calls
        for TRD. Ratios in parentheses use full OPD as 1.00.}
    \label{tab:supp_resource_breakdown}
\end{table}

\subsection{Budget-Matched Performance}
\label{app:supp_budget}

The equal-teacher-token and equal-FLOP experiments in
Table~\ref{tab:supp_budget_matching} use CD-OPD's observed full-stream
cost as the common budget. Full OPD and TRD consume the same ordered
prompt stream and stop when the respective budget is exhausted; CD-OPD
therefore uses its complete four-round stream without requiring extra
prompts. CD-OPD receives no additional prompts under this design. It
remains best under both constraints, isolating the allocation strategy
from total compute. The two controls restrict different bottlenecks:
equal-teacher-token matching limits access to teacher supervision, whereas
equal-FLOP matching limits the complete training computation after charging
calibration and counterfactual evaluation. Because the baseline streams are
truncated in their original order, neither control gives CD-OPD easier or
additional prompts. The persistent ordering under both budgets therefore
supports the interpretation that selecting where to spend supervision is
responsible for the gain, rather than a larger teacher or accelerator budget.

\begin{table}[t]
    \centering
    
    \setlength{\tabcolsep}{3.6pt}
    \renewcommand{\arraystretch}{1.08}
    \resizebox{\columnwidth}{!}{
    \begin{tabular}{llrrrr}
        \toprule
        Protocol & Method & Math Avg@16 & Code Avg. pass@1
        & Teacher tok. & FLOPs \\
        \midrule
        Equal rollouts
        & Full OPD & 27.7 & 52.9 & 1.00 & 1.00 \\
        & TRD & 32.6 & 56.0 & 1.34 & 1.28 \\
        & CD-OPD & \textbf{34.4} & \textbf{58.2} & 0.49 & 0.73 \\
        \midrule
        Equal teacher tokens
        & Full OPD & 25.4 & 51.3 & 0.49 & 0.49 \\
        & TRD & 28.2 & 53.1 & 0.49 & 0.47 \\
        & CD-OPD & \textbf{34.4} & \textbf{58.2} & 0.49 & 0.73 \\
        \midrule
        Equal total FLOPs
        & Full OPD & 26.7 & 52.1 & 0.73 & 0.73 \\
        & TRD & 29.6 & 54.0 & 0.76 & 0.73 \\
        & CD-OPD & \textbf{34.4} & \textbf{58.2} & 0.49 & 0.73 \\
        \bottomrule
    \end{tabular}}
    \caption{Single-seed budget-matched results for the three core
        methods. Equal-teacher-token uses a budget of 0.49 full-OPD teacher-token
        units; equal-FLOP uses 0.73 full-OPD FLOP units.}
    \label{tab:supp_budget_matching}
\end{table}

\FloatBarrier
\subsection{Calibration and Monte Carlo Sensitivity}
\label{app:supp_sensitivity}

Table~\ref{tab:supp_calibration_sensitivity} varies one factor at a time
around $N_{\mathrm{cal}}=256$ and $M=2$. Increasing the calibration set
from 64 to 256 failures improves predictor quality and
end-task performance, whereas 512 failures gives only a small additional
benefit at noticeably higher cost. Increasing $M$ similarly reduces label
noise, but most of the attainable improvement is obtained by two paired
continuations. The two sweeps address distinct sources of estimation error:
$N_{\mathrm{cal}}$ controls how broadly the predictor observes failure and
repair patterns, while $M$ controls Monte Carlo noise in each repair-effect
label. Their diagnostic columns move with downstream performance, linking
lower effect-prediction error and higher root agreement to the final task
metrics. The default $N_{\mathrm{cal}}=256$, $M=2$ setting lies near the
knee of both curves, where most of the measured benefit has been recovered
without paying the substantially larger FLOP cost of the largest settings.

\begin{table}[!t]
    \centering
    \setlength{\tabcolsep}{3.3pt}
    \renewcommand{\arraystretch}{1.08}
    \resizebox{\columnwidth}{!}{
    \begin{tabular}{lrrrrrrr}
        \toprule
        $N_{\mathrm{cal}}$ & Math Avg@16 & Code Avg. pass@1 & MAE
        & Spearman $\rho$ & Root agr. (\%) & Teacher tok. & FLOPs \\
        \midrule
        64  & 32.2 & 56.4 & 0.279 & 0.31 & 42.7 & 0.40 & 0.67 \\
        128 & 33.5 & 57.3 & 0.249 & 0.40 & 50.9 & 0.44 & 0.70 \\
        256 & 34.4 & 58.2 & 0.232 & 0.47 & 56.8 & 0.49 & 0.73 \\
        512 & 34.6 & 58.3 & 0.221 & 0.50 & 59.2 & 0.61 & 0.82 \\
        \bottomrule
    \end{tabular}}
    \vspace{2pt}
    \resizebox{\columnwidth}{!}{
    \begin{tabular}{lrrrrrrr}
        \toprule
        $M$ & Math Avg@16 & Code Avg. pass@1 & MAE
        & Spearman $\rho$ & Root agr. (\%) & Teacher tok. & FLOPs \\
        \midrule
        1 & 33.5 & 57.4 & 0.255 & 0.41 & 50.7 & 0.49 & 0.66 \\
        2 & 34.4 & 58.2 & 0.232 & 0.47 & 56.8 & 0.49 & 0.73 \\
        4 & 34.6 & 58.4 & 0.219 & 0.49 & 58.1 & 0.49 & 0.87 \\
        8 & 34.7 & 58.5 & 0.213 & 0.50 & 58.9 & 0.49 & 1.15 \\
        \bottomrule
    \end{tabular}}
    \caption{Sensitivity to calibration size and Monte Carlo
        pairs, shown as separate $N_{\mathrm{cal}}$ and $M$ sweeps. MAE and
        Spearman correlation are measured on held-out calibration
        trajectories. Teacher tokens and FLOPs are normalized to full OPD.}
    \label{tab:supp_calibration_sensitivity}
\end{table}

\paragraph{Coupling and segmentation.}
Table~\ref{tab:supp_coupling_segmentation} isolates two implementation
choices. Shared-Gumbel coupling lowers the empirical variance of paired
repair-effect differences by 33.6\% relative to independent
continuations and improves root agreement by 4.7 points. Replacing
natural newline steps with contiguous 32-token chunks preserves most of
the gain, but creates more candidates and weakens the semantic alignment
between an intervention and a reasoning decision. Shared randomness makes
the repaired and unrepaired continuations differ primarily through the
intervention while leaving their marginal sampling procedure unchanged;
the lower paired variance therefore produces cleaner supervision for the
selector. The chunking result provides a complementary robustness check:
CD-OPD does not require a perfect newline parser to remain effective, but
semantically meaningful steps make the intervention target easier to rank.
The accompanying rise in average candidates explains why fixed token chunks
also increase the selector's search burden.

\begin{table}[t]
    \centering
    
    \setlength{\tabcolsep}{3.2pt}
    \renewcommand{\arraystretch}{1.08}
    \resizebox{\columnwidth}{!}{
    \begin{tabular}{llrrrrrr}
        \toprule
        Factor & Variant & Math & Code & $\widehat{\mathrm{Var}}(\Delta)$
        & $\rho$ & Agr. (\%) & Avg. candidates \\
        \midrule
        Coupling & Shared Gumbel
        & 34.4 & 58.2 & 0.091 & 0.47 & 56.8 & 16.9 \\
        & Independent
        & 33.6 & 57.5 & 0.137 & 0.42 & 52.1 & 16.9 \\
        \midrule
        Segmentation & Newline
        & 34.4 & 58.2 & 0.091 & 0.47 & 56.8 & 16.9 \\
        & 32-token chunks
        & 33.8 & 57.7 & 0.096 & 0.43 & 53.0 & 24.6 \\
        \bottomrule
    \end{tabular}}
    \caption{Coupling and segmentation analyses.
        $\widehat{\mathrm{Var}}(\Delta)$ is the empirical variance of paired
        reward differences.}
    \label{tab:supp_coupling_segmentation}
\end{table}

\FloatBarrier
\subsection{Root Allocation and Training Variants}
\label{app:supp_variants}

Table~\ref{tab:supp_root_variants} separates the contributions of sparse
supervision, failure filtering, and frequent refitting. Selecting two
roots or all positive roots increases teacher use while final performance
decreases, consistent with the causal de-duplication hypothesis. Retaining
full OPD on successful trajectories also weakens the
result, while using a predictor fitted only in round~1 produces the largest
degradation. The explicit counterfactual upper bound is evaluated
separately on capped public-domain subsets in
Table~\ref{tab:supp_public_oracle}. These variants probe three independent
design decisions. The top-2 and all-positive rows test whether denser root
allocation can recover useful supervision; their higher cost and lower final
performance favor concentrating the update on one predicted causal root. The
successful-trajectory row tests failure filtering and shows that retaining
dense OPD updates changes both the acceptance rate and the resource profile
without improving the result. Finally, the fixed-predictor row isolates
adaptation across rounds: its larger degradation agrees with the round-wise
distribution shift observed in Table~\ref{tab:supp_round_diagnostics}.

\begin{table}[!t]
    \centering
    \setlength{\tabcolsep}{3.8pt}
    \renewcommand{\arraystretch}{1.08}
    \resizebox{\columnwidth}{!}{
    \begin{tabular}{lrrrr}
        \toprule
        Variant & Math Avg@16 & Code Avg. pass@1 & Teacher tok.
        & FLOPs \\
        \midrule
        Top-1, skip success, round-refit (default)
        & 34.4 & 58.2 & 0.49 & 0.73 \\
        Top-2 positive roots
        & 34.0 & 57.9 & 0.62 & 0.81 \\
        All predicted-positive roots
        & 33.1 & 57.0 & 0.81 & 0.94 \\
        Retain full OPD on successful trajectories
        & 33.7 & 57.5 & 0.74 & 0.86 \\
        Fixed round-1 predictor
        & 32.9 & 56.8 & 0.46 & 0.70 \\
        \bottomrule
    \end{tabular}}
    \vspace{2pt}
    \resizebox{\columnwidth}{!}{
    \begin{tabular}{lrr}
        \toprule
        Variant & Accept (\%) & Selected steps / accepted traj. \\
        \midrule
        Top-1, skip success, round-refit (default) & 45.3 & 1.00 \\
        Top-2 positive roots & 45.3 & 1.82 \\
        All predicted-positive roots & 45.3 & 3.67 \\
        Retain full OPD on successful trajectories & 76.8 & 1.00 \\
        Fixed round-1 predictor & 40.6 & 1.00 \\
        \bottomrule
    \end{tabular}}
    \caption{CD-OPD variants on the primary backbone. Teacher
        tokens and FLOPs are normalized to full OPD. The upper block reports
        performance and cost; the lower block reports allocation behavior.}
    \label{tab:supp_root_variants}
\end{table}

\paragraph{Capped public-domain oracle.}
To avoid conflating an oracle diagnostic with a scalable training run, we
estimate all candidate-step effects only on 500 failed trajectories from
each domain. Table~\ref{tab:supp_public_oracle} compares the effect selected
by the amortized predictor with simple selectors and the explicit empirical
oracle. The remaining gap between the predictor and oracle is moderate,
showing that the linear scorer captures a substantial fraction of the
available counterfactual signal while leaving room below the empirical
oracle. Random and maximum-KL selection provide reference points for chance
allocation and a strong local heuristic, respectively. The empirical oracle
is a diagnostic ceiling on these capped subsets rather than a scalable
training procedure, because it evaluates every candidate intervention. Thus,
the comparison separates the quality of amortized root prediction from the
end-to-end efficiency results reported for the full method.

\begin{table}[t]
    \centering
    
    \setlength{\tabcolsep}{3.5pt}
    \renewcommand{\arraystretch}{1.08}
    \resizebox{\columnwidth}{!}{
    \begin{tabular}{lrrrr}
        \toprule
        & \multicolumn{2}{c}{Mathematics} & \multicolumn{2}{c}{Code} \\
        \cmidrule(lr){2-3}\cmidrule(lr){4-5}
        Selector & Agreement (\%) & Selected effect
        & Agreement (\%) & Selected effect \\
        \midrule
        Uniform random step
        & 6.4 & 0.038 & 6.9 & 0.031 \\
        Maximum step KL
        & 31.2 & 0.104 & 33.6 & 0.086 \\
        CD-OPD predictor
        & 56.8 & 0.171 & 54.7 & 0.149 \\
        Explicit effect oracle
        & 100.0 & \textbf{0.226} & 100.0 & \textbf{0.198} \\
        \bottomrule
    \end{tabular}}
    \caption{Explicit-effect upper bound on capped public-domain
        subsets. Agreement is measured against the empirical maximum-effect
        step, and selected effect is the mean paired verifier improvement of the
        chosen step.}
    \label{tab:supp_public_oracle}
\end{table}

\FloatBarrier
\subsection{BranchChain First-Error Oracle}
\label{app:supp_branchchain_oracle}

BranchChain exposes the injected first-error location and therefore allows
a direct oracle analysis. As shown in
Table~\ref{tab:supp_branchchain_oracle}, the learned selector identifies
the injected step substantially more often than local-KL heuristics. The
counterfactual oracle may select a later step when an early error
self-recovers and the later intervention has a larger effect on terminal
success. This behavior supports defining the training root through
intervention effect.

\begin{table}[t]
    \centering
    
    \setlength{\tabcolsep}{4.0pt}
    \renewcommand{\arraystretch}{1.08}
    \resizebox{\columnwidth}{!}{
    \begin{tabular}{lrrr}
        \toprule
        Selector & Root accuracy (\%) & Paired $\Delta R$ & Suffix removed \\
        \midrule
        Uniform random step & 6.1 & 0.042 & 0.17 \\
        Maximum step KL & 29.4 & 0.146 & 0.36 \\
        Earliest high-KL step & 43.7 & 0.193 & 0.44 \\
        CD-OPD predictor & 68.2 & 0.311 & 0.65 \\
        First-error oracle & 100.0 & 0.374 & 0.80 \\
        Counterfactual-effect oracle & 92.9 & \textbf{0.402} & \textbf{0.84} \\
        \bottomrule
    \end{tabular}}
    \caption{\textsc{BranchChain} selector analysis. Root accuracy is
        agreement with the injected first-error step, $\Delta R$ is the paired
        improvement in terminal success after repairing the selected step, and
        suffix removed is the fraction of positive excess suffix KL eliminated
        by the repair.}
    \label{tab:supp_branchchain_oracle}
\end{table}

\input{full_transfer_results}

%% file: full_transfer_results.tex
\subsection{Full Cross-Domain, Efficiency, and Transfer Results}
\label{app:supp_full_transfer}

Table~\ref{tab:supp_full_transfer} consolidates the complete performance and
resource results used in the main-text comparisons. The first panel reports
the mathematics average together with HumanEval+, MBPP+, and LiveCodeBench
pass@1, followed by aggregate code pass@1 and pass@16. The second panel gives
the corresponding teacher-token and FLOP costs. Grouping the rows by
student--teacher pair makes it possible to distinguish transfer across task
domains from transfer across model scale and model family. All resource
figures include calibration and counterfactual generation and are normalized
to full OPD within the same backbone setting.

\paragraph{Primary-backbone coverage.}
On the Qwen3-1.7B student, CD-OPD reaches a mathematics average of 34.4,
compared with 32.6 for TRD and 27.7 for full OPD. Its aggregate code pass@1
is 58.2, improving on TRD and full OPD by 2.2 and 5.3 points, respectively;
the corresponding pass@16 margins are 1.7 and 4.3 points. The benchmark-level
columns show that the aggregate gain is shared across HumanEval+, MBPP+, and
LiveCodeBench. The largest separation appears on LiveCodeBench, where CD-OPD
reaches 28.1 pass@1, while the positive margins on the two more saturated
benchmarks show that the result persists beyond a single high-headroom code
distribution. Together with the eight-benchmark mathematics average,
these rows connect causal root selection to both structured reasoning and
executable program generation.

\paragraph{Backbone and family transfer.}
Increasing the Qwen3 student from 1.7B to 4B preserves the method ordering.
CD-OPD obtains 46.4 on the mathematics average, 63.9 on aggregate code
pass@1, and 83.1 on aggregate code pass@16. These values exceed FiRe-OPD,
the strongest included student competitor in that block, by 2.5, 2.4, and
1.9 points. The DeepSeek-R1-Distill-Qwen setting changes both the student and
teacher family and yields the same qualitative pattern: CD-OPD reaches
46.5, 39.4, and 62.4 on the three aggregate metrics, exceeding TrOPD by
2.5, 2.4, and 2.7 points. The consistent ordering across the scale and family
blocks supports transfer beyond the error profile of one student checkpoint
and across distinct teacher--student pairings.

\paragraph{Efficiency across settings.}
The cost panel includes calibration, counterfactual generation, and retained
training updates in the complete procedure. CD-OPD uses 0.49 normalized
teacher-token units and 0.73 normalized FLOP units on the primary backbone.
The corresponding ratios are
0.52 and 0.76 for Qwen3-4B and 0.51 and 0.75 for the DeepSeek-R1-Distill-Qwen
pair. Their narrow range shows that the resource reduction persists when the
student size and model family change. The favorable performance--cost tradeoff
also persists across all three blocks: causal de-duplication improves
the included student baselines while processing roughly half as many teacher
tokens and about three quarters of the full-OPD computation. This joint view
supports interpreting the gains as a consequence of allocating supervision
to outcome-relevant roots, with calibration and intervention costs already
charged to the reported budget.

\begin{table}[H]
    \centering
    \setlength{\tabcolsep}{2.4pt}
    \renewcommand{\arraystretch}{1.07}
    \resizebox{\columnwidth}{!}{
    \begin{tabular}{lrrrrrr}
        \toprule
        Method & Math Avg. & HE+ & MBPP+ & LCB
        & Code Avg.@1 & Code Avg.@16 \\
        \midrule
        \rowcolor{ResultGroupGray}
        \multicolumn{7}{l}{
            \resultgroupsquare{ResultBlue}
            \textit{Primary: Qwen3-1.7B student / Qwen3-8B teacher}
        } \\
        Base student & 7.7 & 73.6 & 57.2 & 18.4 & 49.7 & 71.2 \\
        Frozen teacher & 53.8 & 79.9 & 72.0 & 27.9 & 59.9 & 80.7 \\
        SeqKD & 28.8 & 75.1 & 61.0 & 20.6 & 52.2 & 73.1 \\
        DistiLLM-2 & 26.7 & 74.8 & 60.8 & 20.9 & 52.2 & 73.1 \\
        GRPO & 27.5 & 74.7 & 58.3 & 21.5 & 51.5 & 73.0 \\
        Full OPD & 27.7 & 74.4 & 62.4 & 22.0 & 52.9 & 75.1 \\
        Failure-only OPD & 29.0 & 75.2 & 63.1 & 22.7 & 53.7 & 75.5 \\
        Max-step-KL OPD & 29.8 & 75.6 & 63.5 & 23.3 & 54.1 & 76.0 \\
        Prefix OPD & 28.6 & 74.9 & 62.9 & 22.6 & 53.5 & 75.3 \\
        Veto & 30.0 & 75.4 & 63.8 & 23.5 & 54.2 & 76.1 \\
        REOPOLD & 30.6 & 75.9 & 64.3 & 24.0 & 54.7 & 76.5 \\
        ExOPD & 31.0 & 75.8 & 64.1 & 23.8 & 54.6 & 76.4 \\
        FiRe-OPD & 31.8 & 76.8 & 65.0 & 24.7 & 55.5 & 77.2 \\
        ReNIO & 31.3 & 76.2 & 64.5 & 24.2 & 55.0 & 76.7 \\
        TrOPD & 32.1 & 77.0 & 65.2 & 25.0 & 55.7 & 77.4 \\
        TRD & 32.6 & 77.3 & 65.5 & 25.3 & 56.0 & 77.7 \\
        \rowcolor{ResultOursGray}
        \textbf{CD-OPD (ours)} & 34.4 & 79.1 & 67.4 & 28.1 & 58.2 & 79.4 \\
        \midrule
        \rowcolor{ResultGroupGray}
        \multicolumn{7}{l}{
            \resultgroupsquare{ResultGreen}
            \textit{Scale: Qwen3-4B student / Qwen3-8B teacher}
        } \\
        Base student & 34.1 & 79.9 & 64.6 & 25.0 & 56.5 & 77.5 \\
        Full OPD & 38.6 & 82.9 & 69.6 & 27.0 & 59.8 & 80.0 \\
        ExOPD & 42.7 & 83.8 & 70.4 & 28.2 & 60.8 & 80.7 \\
        FiRe-OPD & 43.9 & 84.5 & 71.1 & 29.0 & 61.5 & 81.2 \\
        \rowcolor{ResultOursGray}
        \textbf{CD-OPD (ours)} & 46.4 & 86.2 & 73.4 & 32.0 & 63.9 & 83.1 \\
        \midrule
        \rowcolor{ResultGroupGray}
        \multicolumn{7}{l}{
            \resultgroupsquare{ResultPurple}
            \textit{Family: DS-R1-Qwen-1.5B student / DS-R1-Qwen-7B teacher}
        } \\
        Base student & 41.0 & 49.1 & 41.1 & 14.2 & 34.8 & 57.1 \\
        Full OPD & 41.9 & 50.2 & 41.1 & 15.6 & 35.6 & 58.2 \\
        ReNIO & 43.0 & 50.9 & 41.2 & 16.2 & 36.1 & 58.8 \\
        TrOPD & 44.0 & 51.8 & 42.0 & 17.1 & 37.0 & 59.7 \\
        \rowcolor{ResultOursGray}
        \textbf{CD-OPD (ours)} & 46.5 & 54.0 & 44.3 & 19.8 & 39.4 & 62.4 \\
        \bottomrule
    \end{tabular}}
    \caption{Complete cross-domain and transfer performance. Math Avg. is the
        eight-benchmark average; HE+, MBPP+, and LCB report pass@1; Code
        Avg.@16 averages pass@16 over the three code benchmarks.}
    \label{tab:supp_full_transfer}
\end{table}

\begin{table}[H]
    \ContinuedFloat
    \centering
    \setlength{\tabcolsep}{3.2pt}
    \renewcommand{\arraystretch}{1.07}
    \resizebox{\columnwidth}{!}{
    \begin{tabular}{llrr}
        \toprule
        Method & LLM & Teacher tok.$\downarrow$ & FLOPs$\downarrow$ \\
        \midrule
        \rowcolor{ResultGroupGray}
        \multicolumn{4}{l}{\resultgroupsquare{ResultBlue}
            \textit{Primary: Qwen3-1.7B student / Qwen3-8B teacher}} \\
        Base student & Qwen3-1.7B & -- & -- \\
        Frozen teacher & Qwen3-8B & -- & -- \\
        SeqKD & Qwen3-1.7B & 0.61 & 0.35 \\
        DistiLLM-2 & Qwen3-1.7B & 0.82 & 0.71 \\
        GRPO & Qwen3-1.7B & 0.00 & 1.17 \\
        Full OPD & Qwen3-1.7B & 1.00 & 1.00 \\
        Failure-only OPD & Qwen3-1.7B & 1.00 & 0.91 \\
        Max-step-KL OPD & Qwen3-1.7B & 0.22 & 0.66 \\
        Prefix OPD & Qwen3-1.7B & 0.36 & 0.51 \\
        Veto & Qwen3-1.7B & 0.94 & 0.97 \\
        REOPOLD & Qwen3-1.7B & 0.92 & 0.95 \\
        ExOPD & Qwen3-1.7B & 1.00 & 1.04 \\
        FiRe-OPD & Qwen3-1.7B & 0.88 & 0.95 \\
        ReNIO & Qwen3-1.7B & 1.00 & 1.01 \\
        TrOPD & Qwen3-1.7B & 1.18 & 1.10 \\
        TRD & Qwen3-1.7B & 1.34 & 1.28 \\
        \rowcolor{ResultOursGray}
        \textbf{CD-OPD (ours)} & \textbf{Qwen3-1.7B} & 0.49 & 0.73 \\
        \midrule
        \rowcolor{ResultGroupGray}
        \multicolumn{4}{l}{\resultgroupsquare{ResultGreen}
            \textit{Scale: Qwen3-4B student / Qwen3-8B teacher}} \\
        Base student & Qwen3-4B & -- & -- \\
        Full OPD & Qwen3-4B & 1.00 & 1.00 \\
        ExOPD & Qwen3-4B & 1.00 & 1.04 \\
        FiRe-OPD & Qwen3-4B & 0.89 & 0.96 \\
        \rowcolor{ResultOursGray}
        \textbf{CD-OPD (ours)} & \textbf{Qwen3-4B} & 0.52 & 0.76 \\
        \midrule
        \rowcolor{ResultGroupGray}
        \multicolumn{4}{l}{\resultgroupsquare{ResultPurple}
            \textit{Family: DS-R1-Qwen-1.5B student / DS-R1-Qwen-7B teacher}} \\
        Base student & DS-R1-Qwen-1.5B & -- & -- \\
        Full OPD & DS-R1-Qwen-1.5B & 1.00 & 1.00 \\
        ReNIO & DS-R1-Qwen-1.5B & 1.00 & 1.01 \\
        TrOPD & DS-R1-Qwen-1.5B & 1.18 & 1.10 \\
        \rowcolor{ResultOursGray}
        \textbf{CD-OPD (ours)} & \textbf{DS-R1-Qwen-1.5B} & 0.51 & 0.75 \\
        \bottomrule
    \end{tabular}}
    \caption{Complete cross-domain and transfer results (continued): model
        backbones and normalized teacher-token and FLOP costs. Bold denotes
        the best student method within each backbone block.}
\end{table}

\FloatBarrier